\documentclass{article}
\usepackage{iclr2027_conference,times}
\usepackage[T1]{fontenc}
\usepackage[utf8]{inputenc}
\usepackage{amsmath,amssymb,amsthm}
\usepackage{graphicx,booktabs,array}
\usepackage{xcolor}
\usepackage{amsmath,tikz}
\usetikzlibrary{arrows.meta}
\usepackage{hyperref,url}
\usepackage{enumitem}

\graphicspath{{figures/}}
\newcommand{\TC}{\mathrm{TC}^{0}}
\newcommand{\NC}{\mathrm{NC}^{1}}

\usepackage{hyperref,url}
\usepackage{wrapfig}
  \usepackage[capitalise,noabbrev]{cleveref}
  \usepackage{capt-of}
  \usepackage{float}

\title{Depth is not enough:
Compositional\\ generalization in Looped Transformers}
\author{Quentin Guilhot\thanks{Correspondence to: \texttt{quentin.guilhot@eng.ox.ac.uk}},\hspace{0.3em}Hugh Blayney, Xiaowen Dong \\
Department of Engineering Science, University of Oxford
}
\iclrfinalcopy
\renewcommand{\headrulewidth}{0pt}

\begin{document}
\maketitle

\begin{abstract}
Compositional generalization requires reusing familiar operations in new
combinations. For computations whose dependencies form a Directed Acyclic Graph (DAG), this involves both
locating each operation's operands (syntax inference) and computing with them (syntax execution). Looped Transformers have demonstrated impressive generalization abilities by repeatedly applying a shared block, but it is unclear to what tasks they can generalize and why. In this work we introduce a task ladder, from prefix scans to serialized arithmetic trees, that progressively increases the difficulty of syntax inference. Models are trained on small compositions and tested on larger ones. The reference computation of every task is fully known, but models must infer its syntax from the input and then execute it. This lets us supply the true operand positions to a trained model and test the cause of a compositional failure. On this ladder, looped models fit every task in the training range but extrapolate only when each operand lies at a fixed offset from its operation. Larger models, other positional encodings, chain-of-thought and a pretrained 3.5B looped model do not close this gap. Test-time interventions identify syntax inference as a main cause of this failure: restricting a frozen model's attention to the true operand positions repairs extrapolation on scans and, one depth beyond training, most of it on trees. A per-operation error decomposition supports this: beyond the training range, wrong tree operators attend away from their operands. Adding iterations, by contrast, does not help: beyond a few iterations, accuracy stops improving. Computational depth is therefore not enough: looped models must also learn to locate operands in a way that holds beyond the training range. Our results highlight limitations of current looped models and improve our understanding of what enables compositional generalization.
\end{abstract}

\section{Introduction}
\label{sec:introduction}

Solving a task at test time can require combining familiar operations in ways unseen during training. For example, multiplying longer integers with the standard written algorithm
reuses the same single-digit products, additions, and carry operations, but
requires coordinating them across more intermediate results
\citep{dziriFaithFateLimits2023}. Knowing the local operations is therefore
not enough: their outputs must also be combined in the correct way.
This distinction is central to compositional generalization.
\citet{rivelandCompositionalityContinuumPrinciple2026a} organize
compositionality along the expressivity of reusable \emph{modules}
and the complexity of the \emph{syntax} that combines them. Work on discovering reusable modules \citep{schugDiscoveringModularSolutions2023} addresses the first, but failures such as longer multiplication arise in the second. We therefore study how a fixed repertoire of learned operations can be composed into structures larger than those encountered during training.
Within this setting, we distinguish
\emph{syntax inference}, i.e., determining which intermediate results each
operation should use (its \emph{operands}), from \emph{syntax execution}, i.e., carrying out the
resulting composition.

We study computations that admit a Directed Acyclic Graph (DAG), with nodes
representing operations and directed edges specifying the intermediate results
they consume. This connects our setting to computational-graph analyses of
compositional tasks \citep{dziriFaithFateLimits2023}. In this work, \emph{syntax} is the set of operation labels together with
  which operands each operation takes, in order. Operation labels are visible in
  our inputs, but no token names an operation's operands, so syntax inference amounts to locating them by position in the serialized input. We further say a model has \emph{operand access} when it
  attends to those positions. In each task the rule determining operand positions is fixed, but we test its application to larger compositions than those seen at training time. A
  model may therefore execute a composition correctly when its operands are
  supplied (successful syntax execution), yet fail to locate them itself (failed syntax inference).

  As compositions grow, solving them may require additional sequential
  computation. Fixed-depth Transformers impose a fixed number of computational
  stages. Under precision and computability assumptions, their expressivity
  is bounded by the circuit class $\TC$, whereas, for instance, general
  Boolean formula evaluation is $\NC$-complete
  \citep{merrillParallelismTradeoffLimitations2023a,
  bussOptimalParallelAlgorithm1992}.
  Under the common assumption that these classes differ, fixed depth cannot support all such
  computations at arbitrary size. Chain-of-thought (CoT) generation offers one
  solution, introducing sequential computation through additional generated
  tokens \citep{merrillParallelismTradeoffLimitations2023a}. Looped Transformers offer another: repeating a shared block lets effective
  depth grow without new parameters, in hidden states instead of generated
  tokens, so looped models need no reasoning traces for training and do not
  lengthen the context window \citep{saunshiReasoningLatentThoughts2025,geipingScalingTestTimeCompute2025}.
  These expressivity results show what added depth can theoretically compute but not what training finds: they do not guarantee that a looped model learns an algorithm that generalizes.
  Nor do they separate syntax inference from syntax execution:
  additional computation may support either.

Real-world inputs, such as programs, formulas or chains of tool
  calls \citep{popescuLoopedLanguageModels2026}, are not designed to match an
  architecture, so a model must
  perform syntax inference,
  locating operands itself.
  Despite the strong extrapolation results of looped models on algorithmic
  tasks \citep{bansalEndtoendAlgorithmSynthesis2022,
  fanLoopedTransformersLength2025}, their architecture is typically well-matched to the task's dependencies, so the model never has to infer the syntax.
  For instance, in prefix sum and maze tasks, each step needs
  only neighboring positions, which is exactly what a convolution attends to
  \citep{bansalEndtoendAlgorithmSynthesis2022}. In the reachability
  experiments of \citet{chenThinkingDeeperNot2026}, adjacency masks supply
  each node's neighbors directly. Thus in both cases it is only the generalization of syntax \emph{execution} that is being tested. Conversely, past work reporting failure of generalization measures only out-of-distribution error, not its cause
  \citep{dziriFaithFateLimits2023,zhouWhatAlgorithmsCan2023}: when a model
  fails on a larger composition, we cannot tell whether it located the wrong operands or lacked the computation to execute them.

This work introduces a rigorous framework that attributes failure of compositional generalization in trained models: it tests whether a failure comes from locating operands or from computing with them. We apply it to looped Transformers, which add depth at test time as recent recurrent-depth language models do \citep{geipingScalingTestTimeCompute2025}.
Our central question is: \emph{When models must infer the syntax they execute, is extra recurrent computation enough to generalize, and if not, what is missing?}
We answer this in three steps: 1) building a task ladder on which the cause of a failure can be tested, 2) asking whether current looped models extrapolate on them, and, 3) where they fail, intervening to test whether computational depth or operand access is the cause. Our contributions are as follows:

\begin{itemize}[leftmargin=*]
  \item We introduce \textbf{a novel framework for attributing compositional failure} (\Cref{sec:framework}). We construct a task ladder, from prefix scans to arithmetic trees, comprising simple local operations and representing a controlled increase in the difficulty of locating operands. Each task is defined by an exact reference computation formulated as a DAG. This reference computation links every operation to its operands, allowing us to separate two possible causes of
  failure: syntax inference and syntax execution.

\item We show that \textbf{looped models fail to generalize once operands must be located} (\Cref{sec:failure}). On this ladder, looped Transformers fit every task in the training range. However, they only extrapolate while each operand lies at a fixed offset from its operation, and fail once its position varies. Larger models, other positional encodings,
  chain-of-thought models and a pretrained 3.5B recurrent model do not close
  this gap.

\item We show that \textbf{compositional failure arises mainly from operand access rather than limited depth} (\Cref{sec:diagnosis}). We vary one factor at a time---supplying the true operands at test time and increasing computational depth---in trained models. On one hand, holding computation fixed, restricting a frozen model's attention to the true operand positions repairs extrapolation on scans and, one depth beyond training, most of it on trees. However, restricting it to equally many positions of the model's own choice (top-$k$ attention) does not. On the other hand, keeping the operand access fixed, no iteration budget restores extrapolation. Finally, a per-operation error decomposition traces tree errors to operand access (\Cref{sec:errors}).

\end{itemize}

\section{A framework for attributing compositional failure}
\label{sec:framework}

\subsection{Problem setup}
We consider a model that must evaluate a computation written as a sequence of tokens,
  $x=(x_1,\ldots,x_n)\in\mathcal X^n$, where $\mathcal X$ is the task's
  vocabulary. For example, the expression $(3+5)\times(9-2)$ is given in postfix
  order as $x=(3,5,+,9,2,-,\times)$. Each token is an input value or an
  operation, and the input does not state which earlier tokens each operation
  takes as operands: locating them from the sequence is syntax inference.

Each token $x_i$ specifies a \emph{value} $v_{x_i}$ and a local \emph{function} $f_{x_i}$. Each local function has a fixed arity (the number of previous node outputs it consumes). For function $f_{x_i}$ with arity $a$, the expected \emph{output} at position $i$ is
\begin{equation}
  o_i =
  f_{x_i}\bigl(v_{x_i}; o_{b_1(i;x_{\le i})},\ldots,o_{b_{a}(i;x_{\le i})}
  \bigr),
  \qquad b_k(i;x_{\le i})<i.
  \label{eq:computation}
\end{equation}
Here, $b_k(i;x_{\le i})$ is the position of operand $k$: depending on the task, it depends only on the position $i$ (e.g. the previous position) or also on the tokens up to $i$. The specific positions are set by the task's \emph{binding rule}: in the earlier arithmetic example, $b_1(7;x_{\le 7})=3$ and $b_2(7;x_{\le 7})=6$. Operand order matters,
for example, for subtraction. \Cref{eq:computation} thus defines a DAG: each position is a node, with an
  edge from each operand $b_k(i;x_{\le i})$ to $i$. Since $b_k(i;x_{\le i})<i$, nodes are
  serialized in topological order: every operand precedes its operator. Leaf nodes $l$ encode a function of arity $0$ that returns their own value $v_{x_l}$. Tasks defined by scans (A, B1, B2 below) additionally
use an initial-state node $0$. For single-operand scans we write $b(i)$.

\emph{Syntax inference} is thus the problem of learning $b_k(i;x_{\le i})$ from training examples and applying it to every new input, while \emph{syntax execution} is the application of $f_{x_i}$ to the retrieved operands, propagating intermediate
results across the depth of the computation. The local functions and binding
rule remain fixed between training and testing, but extrapolation requires
applying them to larger compositions.

\paragraph{Error decomposition.} By \Cref{eq:computation}, a wrong output $\hat y_i\neq o_i$ either \emph{propagates} a wrong operand output, to which $f_{x_i}$ is applied correctly, or arises at $i$ in one of three steps: (i) locating the operand positions $b_k(i;x_{\le i})$, i.e.\ operand access; (ii) retrieving their outputs; or (iii) applying $f_{x_i}$. Steps (i) and (ii) are syntax inference and step (iii) syntax execution (\Cref{sec:errors}). In the example above, the error at $\times$ propagates if $-$ outputs $6$ and $\times$ outputs $4$. Otherwise $\times$ misses position $6$ (i), does not retrieve $7$ (ii), or holds $8$ and $7$ but does not output $1$ (iii). Each wrong output receives exactly one label, and other mechanisms fall under these steps: diffuse attention, for instance, is (i) or (ii) (\Cref{app:errsplit}).

We define \emph{reference depth} as follows: first inductively define the depth of each node $i$ as $d_i=0$ for leaves and node $0$ and
  $d_i=1+\max_{k\leq a} d_{b_k(i;x_{\le i})}$ otherwise. Reference depth $D$ is the maximum node depth, $D=\max_i d_i$.
  With correct operand access and local functions, synchronous updates evaluate
  the graph in at most $D$ rounds (\Cref{app:execution}). A model may need
  fewer: associative scans such as task A admit parallel shortcuts
  \citep{liuTransformersLearnShortcuts2022}.

\paragraph{Supplying the syntax.} Since the tasks we define have a known binding rule, the true
  operands can be supplied to a model through an \emph{operand mask}, which
  restricts each position's attention to itself and its operands:
  \begin{equation}
    \mathcal M_i=\{i\}\cup\{b_1(i;x_{\le i}),\ldots,b_{a}(i;x_{\le i})\}.
    \label{eq:mask}
  \end{equation}
  The mask supplies operand \emph{positions} only \footnote{The mask is a set, so it does not say which
  operand is left and which is right, and subtraction depends on the order.
  \Cref{app:oracle} describes how each model recovers the order, and why the
  tree oracle uses role biases instead of RoPE. \Cref{app:fig:oraclerope} shows an oracle that keeps RoPE.} and the model still computes all values. A model trained with
  it need only learn syntax execution. This tells us that if inserting it into a model trained without it restores accuracy, that model failed at syntax inference.
  (\Cref{sec:interventionresults}). Varying the number of iterations while
  holding operand access fixed tests instead whether it lacks computation
  (\Cref{sec:budget}).

\subsection{A task ladder for locating operands}
\label{sec:tasks}

\begin{figure}[t]
  \centering
  \small
  \begin{tabular*}{\linewidth}{@{\extracolsep{\fill}}lccccccc@{}}
  \toprule
   & A & B1 & B2 & \multicolumn{4}{c}{C: postfix trees}\\
  \cmidrule(l){5-8}
  Operand \ldots & & & & ragged & left cat. & right cat. & complete\\
  \midrule
  must be retrieved                   & $\times$ & \checkmark & \checkmark & \checkmark & \checkmark & \checkmark & \checkmark\\
  \;+ at a varying distance           & $\times$ & $\times$ & \checkmark & \checkmark & $\times$ & \checkmark & \checkmark\\
  \;+ located via a derived quantity  & $\times$ & $\times$ & $\times$ & \checkmark & $\times$ & \checkmark & \checkmark\\
  \;+ at distances unseen in training & $\times$ & $\times$ & $\times$ & most & $\times$ & $\times$ & \checkmark\\
  \bottomrule
  \end{tabular*}

  \vspace{8pt}
  \begingroup
  \definecolor{ladderAccent}{HTML}{486477}
  \definecolor{ladderInk}{HTML}{252B30}
  \definecolor{ladderGrey}{HTML}{697177}
  \tikzset{
    ladder token/.style={draw=black!28,fill=white,line width=.4pt,
      rounded corners=.6pt,minimum width=4.4mm,minimum height=5.5mm,
      inner sep=0pt,font=\fontsize{9}{10}\selectfont},
    ladder active/.style={ladder token,draw=ladderAccent!80,
      fill=ladderAccent!6},
    ladder decoy/.style={ladder token,draw=black!12,
      fill=black!4,text=black!35},
    ladder target/.style={ladder token,draw=ladderAccent,
      fill=ladderAccent!18,line width=.65pt},
    ladder edge/.style={-{Stealth[length=1.3mm,width=.95mm]},
      draw=ladderAccent,line width=.65pt},
    ladder small/.style={font=\fontsize{7.3}{8.3}\selectfont,
      text=ladderGrey},
    ladder heading/.style={font=\sffamily\bfseries\fontsize{8.5}{10}\selectfont},
    ladder rule/.style={font=\fontsize{7.3}{8.3}\selectfont},
    ladder edge label/.style={fill=white,inner sep=.6pt,text=ladderAccent,
      font=\sffamily\bfseries\fontsize{7}{8}\selectfont}
  }
  \begin{tikzpicture}[x=1cm,y=1cm,text=ladderInk,
    font=\normalfont\fontsize{8}{9}\selectfont]

  \foreach \x/\panelwidth/\paneltitle in {
    0/2.55/{A\enspace Prefix XOR},
    2.67/2.80/{B1\enspace Ordered scan},
    5.59/3.65/{B2\enspace With decoys},
    9.36/4.40/{C\enspace Ragged tree}} {
    \begin{scope}[xshift=\x cm]
      \draw[draw=black!20,line width=.35pt,fill=white]
        (0,.30) rectangle (\panelwidth,-2.60);
      \node[ladder heading] at ({\panelwidth/2},0) {\paneltitle};
    \end{scope}
  }

  \begin{scope}
    \foreach \j/\bit/\prefixvalue in {1/1/1,2/1/0,3/0/0,4/1/1} {
      \node[ladder token,minimum width=4mm] (a\j)
        at ({.525+.50*(\j-1)},-1.03) {\bit};
      \node at ({.525+.50*(\j-1)},-1.58) {$\prefixvalue$};
    }
    \foreach \j/\k in {1/2,2/3,3/4}
      \draw[ladder edge] (a\j.north) to[out=75,in=105] (a\k.north);
    \node[ladder small] at (1.275,-1.87) {prefix values (parity)};
    \node[ladder rule] at (1.275,-2.30) {$b(i)=i-1$};
  \end{scope}

  \begin{scope}[xshift=2.67cm]
    \foreach \j/\glyph in {1/P,2/Q,3/P}
      \node[ladder token] (b\j)
        at ({.55+.85*(\j-1)},-1.03) {$\glyph$};
    \foreach \j/\k in {1/2,2/3}
      \draw[ladder edge] (b\j.north) to[out=75,in=105] (b\k.north);
    \node at (1.40,-1.58) {$P,Q\in S_3$};
    \node[ladder small] at (1.40,-1.87) {order matters};
    \node[ladder rule] at (1.40,-2.30) {$b(i)=i-1$};
  \end{scope}

  \begin{scope}[xshift=5.59cm]
    \foreach \j/\glyph/\flag/\kind in {
      1/P/1/active,2/{\cdot}/0/decoy,3/{\cdot}/0/decoy,
      4/Q/1/active,5/{\cdot}/0/decoy,6/P/1/active} {
      \node[ladder \kind] (d\j)
        at ({.50+.53*(\j-1)},-1.03) {$\glyph$};
      \node[text=ladderGrey] at ({.50+.53*(\j-1)},-1.58) {$\flag$};
    }
    \draw[ladder edge] (d1.north)
      .. controls +(0,.52) and +(0,.52) .. (d4.north);
    \draw[ladder edge] (d4.north)
      .. controls +(0,.39) and +(0,.39) .. (d6.north);
    \node[ladder small] at (1.825,-1.87) {counted flag $c_j$};
    \node[ladder rule] at (1.825,-2.30) {$b(i)=\max\{j<i:c_j=1\}$};
  \end{scope}

  \begin{scope}[xshift=9.36cm]
    \foreach \j/\glyph/\stacklevel/\kind/\heightcolour in {
      1/3/1/token/ladderAccent,2/5/2/token/ladderGrey,
      3/9/3/token/ladderGrey,4/+/2/active/ladderGrey,
      5/2/3/token/ladderGrey,6/-/2/active/ladderGrey,
      7/{\times}/1/target/ladderAccent} {
      \node[ladder \kind,minimum width=4.5mm] (t\j)
        at ({.52+.56*(\j-1)},-1.03) {$\glyph$};
      \node[text=\heightcolour] at ({.52+.56*(\j-1)},-1.58) {$\stacklevel$};
    }
    \draw[ladder edge] (t1.north)
      .. controls +(0,.50) and +(0,.50) ..
      node[pos=.46,ladder edge label] {L} (t7.north west);
    \draw[ladder edge] (t6.north)
      .. controls +(0,.25) and +(0,.25) ..
      node[pos=.46,ladder edge label] {R} (t7.north east);
    \node[ladder small] at (2.20,-1.87) {stack height $h(j)$};
    \node[ladder rule] at (2.20,-2.30) {$b_1(i)=\max\{j<i:h(j)=h(i)\}$};
  \end{scope}

  \def\rowtwo{-3.02}
  \foreach \x/\paneltitle in {
    0/{C\enspace Left caterpillar},
    4.63/{C\enspace Right caterpillar},
    9.26/{C\enspace Complete tree}} {
    \begin{scope}[xshift=\x cm,yshift=\rowtwo cm]
      \draw[draw=black!20,line width=.35pt,fill=white]
        (0,.30) rectangle (4.50,-2.15);
      \node[ladder heading] at (2.25,0) {\paneltitle};
    \end{scope}
  }

  \begin{scope}[yshift=\rowtwo cm]
    \foreach \j/\glyph/\stacklevel/\kind in {
      1/3/1/token,2/5/2/token,3/+/1/active,4/9/2/token,
      5/-/1/active,6/2/2/token,7/{\times}/1/active} {
      \node[ladder \kind,minimum width=4.5mm] (lc\j)
        at ({.57+.56*(\j-1)},-.95) {$\glyph$};
      \node[text=ladderGrey] at ({.57+.56*(\j-1)},-1.43) {$\stacklevel$};
    }
    \foreach \s/\t in {1/3,3/5,5/7}
      \draw[ladder edge] (lc\s.north)
        .. controls +(0,.34) and +(0,.34) .. (lc\t.north);
    \node[ladder rule] at (2.25,-1.85) {distance always $2$};
  \end{scope}

  \begin{scope}[xshift=4.63cm,yshift=\rowtwo cm]
    \foreach \j/\glyph/\stacklevel/\kind in {
      1/3/1/token,2/5/2/token,3/9/3/token,4/2/4/token,
      5/+/3/active,6/-/2/active,7/{\times}/1/active} {
      \node[ladder \kind,minimum width=4.5mm] (rc\j)
        at ({.57+.56*(\j-1)},-.95) {$\glyph$};
      \node[text=ladderGrey] at ({.57+.56*(\j-1)},-1.43) {$\stacklevel$};
    }
    \foreach \s/\t/\h in {3/5/.30,2/6/.42,1/7/.54}
      \draw[ladder edge] (rc\s.north)
        .. controls +(0,\h) and +(0,\h) .. (rc\t.north);
    \node[ladder rule] at (2.25,-1.85) {distance $\le 2D$: seen};
  \end{scope}

  \begin{scope}[xshift=9.26cm,yshift=\rowtwo cm]
    \foreach \j/\glyph/\stacklevel/\kind in {
      1/3/1/token,2/5/2/token,3/+/1/active,4/9/2/token,
      5/2/3/token,6/-/2/active,7/{\times}/1/active} {
      \node[ladder \kind,minimum width=4.5mm] (ct\j)
        at ({.57+.56*(\j-1)},-.95) {$\glyph$};
      \node[text=ladderGrey] at ({.57+.56*(\j-1)},-1.43) {$\stacklevel$};
    }
    \foreach \s/\t/\h in {1/3/.30,4/6/.30,3/7/.42}
      \draw[ladder edge] (ct\s.north)
        .. controls +(0,\h) and +(0,\h) .. (ct\t.north);
    \node[ladder rule] at (2.25,-1.85) {distance $\le 2^D$: unseen};
  \end{scope}
  \end{tikzpicture}
  \endgroup
  \caption{\textbf{The task ladder.} Top: each row adds a requirement on how an
  operation obtains its operand. \emph{Retrieved}: the value cannot be obtained by
  counting over the prefix (A's parity can). \emph{Varying distance}: the offset
  changes across positions (B2: $2$--$4$; left caterpillars: always $2$).
  \emph{Derived quantity}: the position depends on a latent quantity computed from the
  prefix (C: stack height). \emph{Unseen distances}: offsets
  above the training maximum of $16$. Bottom: arrows connect each operation to its
  operands (for the ragged tree, only the root's). Gray numbers are what the binding
  rule reads: the flag $c_j$ in B2 and the stack height $h(j)$ in C. ``Seen'' and
  ``unseen'' compare distances at test depths $5$--$8$ with training depths $1$--$4$.}
  \label{fig:ladder}
  \end{figure}
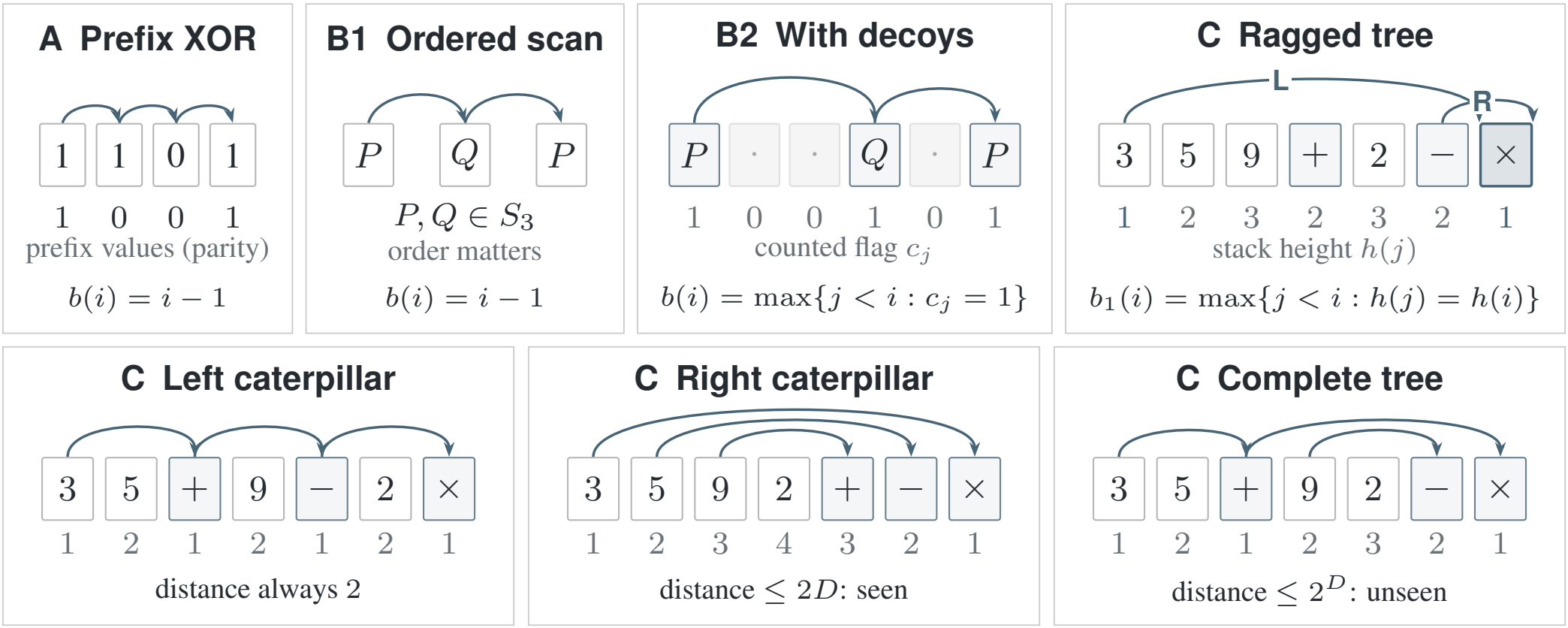

Our ladder comprises four tasks, and each step on the ladder introduces a more complex binding rule for the model to learn. \Cref{fig:ladder} (bottom) gives an example of each, with arrows from operands to their operators. \Cref{fig:ladder} (top) further specifies which binding rule requirement each task adds to the previous one.
  So that larger compositions add steps without adding new values, every node takes values in the same finite set at every depth (bits for A, $S_3$ for B1 and B2 or $\mathbb Z_{11}$ for C).

\paragraph{A: Prefix XOR.}
For binary inputs, the local operation and reference scan are
\[
  f_{x_i}(v_{x_i}; o_{i-1})=o_{i-1} \oplus v_{x_i},
  \qquad b(i)=i-1,
  \qquad o_0=0,
  \qquad D=n.
\]
For example, $x=(1,1,0,1)$ gives $o=(1,0,0,1)$. This prefix-sum, modulo-two task provides an established recurrent
extrapolation baseline
\citep{bansalEndtoendAlgorithmSynthesis2022}. However, XOR is associative and commutative:
$o_i=(\sum_{j=1}^{i}v_{x_j})\bmod 2$.
This means that each prefix value can alternatively be computed by aggregation \emph{without}
retrieving the preceding state $o_{i-1}$.

\paragraph{B1: Ordered scan.}
We replace bits with elements of $S_3$, the six permutations of
three objects:
\[
  f_{x_i}(v_{x_i}; o_{i-1})=o_{i-1}\circ v_{x_i},
  \qquad b(i)=i-1,
  \qquad o_0=e,
  \qquad D=n,
\]
where $e$ is the identity permutation. For example, $x=(P,Q,P)$ gives $o=(P,\,PQ,\,PQP)$.
As the smallest non-abelian group, $S_3$ makes composition order-sensitive. Thus the preceding state must be retrieved, while
    retaining a small value space and adjacent
access. Related permutation-group tasks appear in studies of
Transformer automata simulation
\citep{liuTransformersLearnShortcuts2022}.

\paragraph{B2: Ordered scan with decoys.}
We keep B1's operation, but each input permutation has a visible
flag $c_i\in\{0,1\}$ marking whether it is counted. Uncounted tokens (decoys) are irrelevant.
At counted positions,
\[
  b(i)=\max\{j<i:c_j=1\},
  \qquad D=\sum_{i=1}^{n}c_i,
  \qquad c_0=1,\quad o_0=e.
\]
For example, omitting leading decoys, in $x=(P,\cdot,\cdot,Q,\cdot,P)$ with $c=(1,0,0,1,0,1)$, the
  counted tokens at positions $4$ and $6$ take their predecessors from positions
  $1$ and $4$, giving $o_6=PQP$ as in B1. Before each counted token, we insert one to three decoys, so the reference predecessor is always two to four positions earlier, in both training and evaluation. The operand is therefore at a
    varying distance, located by a visible flag.

\paragraph{C: Postfix arithmetic trees.}
  Inspired by the tree-based arithmetic tasks used by
  \citet{tangImportanceTaskComplexity2025}, we evaluate nested
  expressions whose depth and structure can be controlled.
  Leaves take values in $\mathbb Z_{11}$, and each internal node
  applies addition, subtraction, or multiplication modulo $11$
  to its left and right operand values. These are the local functions $f_{x_i}$, $x_i\in\{+,-,\times\}$.
  Reference depth $D$ counts internal nodes on the longest
  root-to-leaf path.

  We serialize trees in postfix order: each operator follows its
  left and right subtrees. Let $h(j)$ be the stack height after
  token $j$, increasing by one for a leaf and decreasing by one
  for an operator. The operand positions are
  \begin{equation}
    b_2(i)=i-1,
    \qquad
    b_1(i)=\max\{j<i:h(j)=h(i)\}.
    \label{eq:treebinding}
  \end{equation}
  Unlike B2's visible flag, identifying the
    left operand requires deriving stack height from the input and
  selecting its most recent match. \Cref{app:tasks} gives the derivation for the binding rule.

    Training trees are \emph{ragged}: one branch is forced to depth $D$ and other nodes expand randomly, so depth, stack height and operand distance $i-b_1(i)$ vary together. We also evaluate three families at
matched depth (\Cref{fig:ladder}, bottom). All belong to the
training generator's support through depth $4$, and left and right
caterpillars have equal sampling probability by symmetry. In \emph{left caterpillars} the left operand is always two tokens earlier
and stack height never exceeds two. \emph{Right caterpillars} have the same $2D+1$ tokens, but maximum operand distance $2D$ and stack height $D+1$. Through depth $8$, both stay within the training bounds on length ($31$) and distance ($16$), but right caterpillars exceed the height bound
     ($5$). \emph{Complete trees} have $2^{D+1}-1$ tokens and exceed all
three bounds beyond depth $4$ (\Cref{app:tab:families}). A gap that opens beyond depth $4$ therefore cannot come from depth, length or
  an unseen distance, and would point to the binding rule applied at unseen
  heights.

\paragraph{Generalization setting and metric.}
  Scans (tasks A, B1, B2) are trained up to reference depth $D=8$ and tested
  up to $32$. B2's decoys lengthen the sequence to $2D$--$4D$ tokens without
  adding composition steps. Trees (task C) are trained at depths $1$--$4$ and
  evaluated through depth $8$. Training supervises intermediate computation
  states as well as the final result. We report \emph{root accuracy}, the
  accuracy of the final output (last counted scan state or tree root value).
  Cross-task comparisons concern patterns of extrapolation, not a common
  difficulty scale, because chance level and task structure vary. Protocol details, including evaluation draws (\Cref{app:tab:evaluation}), are in
     \Cref{app:protocol}.

\section{Looped models fail once operands must be located}
  \label{sec:failure}

  We now ask whether looped models extrapolate on the ladder, and whether any
  failure is specific to our model or persists across size, positional encoding
  and chain-of-thought.

     \begin{figure}[t]
  \centering
  \includegraphics[width=0.88\textwidth]{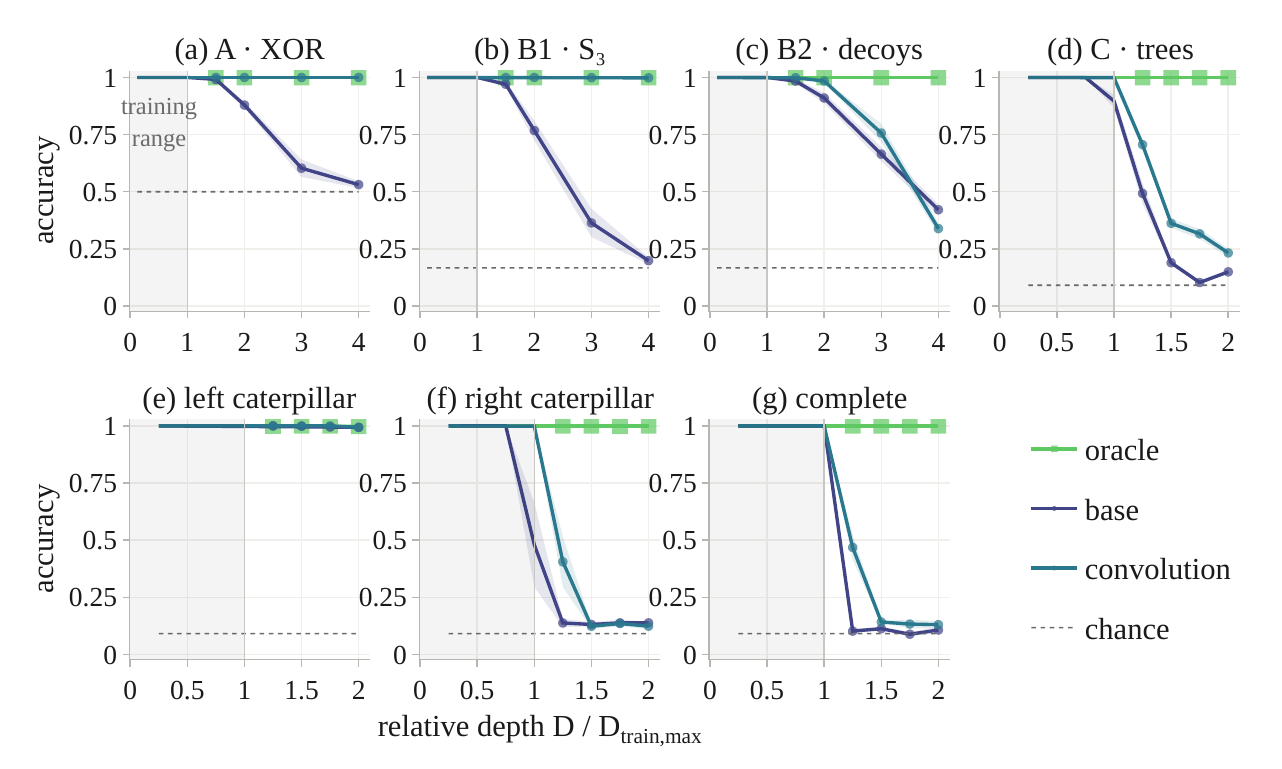}
  \caption{\textbf{Looped models fail once operands must be located.} Accuracy versus relative reference depth
  $D/D_{\mathrm{train,max}}$; the shaded region is the training range.
  Top: the ladder, with ragged trees for C. Bottom: the tree subfamilies of
  task C (\Cref{sec:tasks}) at matched depth. Convolution supports
  A, B1 and left caterpillars but not B2 or C's other structures. The
  oracle model is trained with operand access. Configurations and aggregation details are in
  \Cref{app:protocol}.}
  \label{fig:main}
  \end{figure}
  \paragraph{Models.}
  Our recurrent backbone follows the Fixed-Point Reasoner design
  \citep{movahediFixedPointReasonersStable2026}. Given input embeddings
  $E(x)$, it updates a latent state $z^{(r)}\in\mathbb R^{n\times
  d_{\mathrm{model}}}$ over $R$ iterations:
  \begin{equation}
    z^{(r+1)}=F_\theta(z^{(r)};E(x)),
    \qquad r=0,\ldots,R-1.
    \label{eq:recurrence}
  \end{equation}
  We compare a RoPE-based Transformer \citep{suRoFormerEnhancedTransformer2023}
  (\emph{base}), a variant that replaces RoPE with an in-loop causal
  convolution over a three-token window, inspired by recurrent convolutional
  models \citep{bansalEndtoendAlgorithmSynthesis2022} (\emph{convolution}),
  and a variant trained with the operand mask of \Cref{eq:mask} (\emph{oracle}).
    For trees, the
  oracle additionally receives learned operand-role biases and no RoPE, so it
  is a structured execution control rather than a mask-only change (\Cref{app:tab:arms}). All
  three share one size and training protocol (\Cref{app:tab:training}). At
  evaluation, each model halts adaptively once its state stops changing, up to
  $128$ iterations. Thus, the number of iterations $R$ is set by the model and is a priori
  distinct from the task's reference depth $D$. Implementation details are in
  \Cref{app:protocol}.

  \paragraph{Failure along the ladder.}
  \Cref{fig:main} compares the three models across the ladder (top row). The
  base model fits every task within the training range but deteriorates beyond
  it: at the largest tested depth it reaches approximately $0.53$ on A (chance
  $0.5$), $0.20$ on B1 and $0.43$ on B2 (chance $0.17$), and $0.15$ on ragged
  trees (chance $0.09$). B2 stays above B1 likely because its decoys make training streams about four times longer (\Cref{app:fig:scans}). The convolutional variant generalizes almost
  perfectly on A and B1, where a local neighbourhood matches the reference
  access rule, but not on B2 or ragged trees (about $0.33$ and $0.23$). On trees it keeps long operand distances seen in
  training, which the base model loses (\Cref{app:fig:lookups}). Its mechanism is not yet understood. A wider kernel does not reliably help on B2
     (\Cref{app:fig:conv4}). The oracle model remains near perfect throughout.

  \begin{wrapfigure}[21]{r}{0.42\textwidth}
    \vspace{-10pt}
    \centering
    \includegraphics[width=\linewidth]{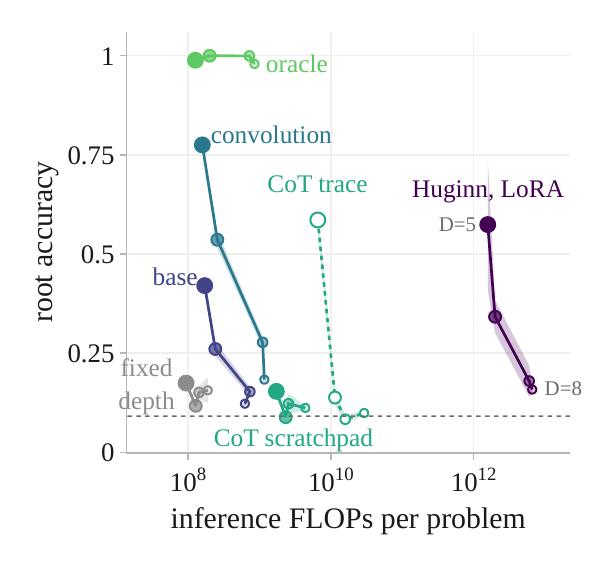}
    \caption{\textbf{Compositional accuracy against test-time FLOPs for other models.} Ragged trees,
    depths 5--8, at each looped model's smallest budget reaching 95\% of its
    best (\Cref{app:flops}). Markers shrink from depth 5 to 8; bands:
    $\pm$1 s.e.}
    \label{fig:flops}
    \vspace{-10pt}
  \end{wrapfigure}

  The tree families reveal contrasting behavior (bottom row). At depth $8$,
  base and convolutional models remain near $0.99$ on left caterpillars, but
  reach $0.14$ and $0.12$ on right caterpillars and $0.11$ and $0.13$ on
  complete trees. Both caterpillars have the same length and only operand distances seen in
    training, but right caterpillars reach unseen stack heights, which locating
    the left operand requires (\Cref{eq:treebinding}). Since both caterpillars have the same length, the contrast points to syntax inference. The base model already scores $0.48$ on right
  caterpillars at depth $4$, although left and right caterpillars are equally
  frequent in training, so part of this gap is a within-distribution
  shape effect. Training four times longer removes it at depth $4$ ($1.00$) and a quarter of right caterpillars in training reduces it ($0.84$), but not beyond (\Cref{app:fig:trainbudget,app:fig:trees}). The convolutional model gives the clearer extrapolation contrast:
  $1.00$ at depth $4$, then collapse.

\paragraph{Failure persists across models and compute.}
    \Cref{fig:flops} compares the looped models with a fixed-depth Transformer
    and two chain-of-thought models, trained on a trace or on a scratchpad
    (\Cref{app:cot}, \Cref{app:tab:cotformats}), and with Huginn, an open-weight recurrent language model
    \citep{geipingScalingTestTimeCompute2025} adapted with LoRA
    (\Cref{app:huginn}, \Cref{app:tab:huginn}). On trees, averaged over depths $5$--$8$, the trace
    model and Huginn reach $0.23$ and $0.31$, against $0.23$ for the base model (\Cref{app:fig:recurrence,app:fig:huginn}).
    Both spend far more compute than the base model, about $40\times$ and
    $10^{4}\times$ its FLOPs, yet fall towards chance as depth grows, while only
    the oracle stays accurate. These comparisons are not matched to the base
    model: the CoT models have twice its parameters and Huginn is a pretrained
    $3.5$B model. Larger CoT trace models, up to $34$M parameters, fail in the same way (\Cref{app:fig:cot}).

    We also change one aspect of the base model at a time
    (\Cref{app:controls}, \Cref{app:tab:controls}). We report accuracy on scans at depth $32$ and on
    trees averaged over depths $5$--$8$. Higher capacity helps models extrapolate on the tasks
    with adjacent operands, reaching $0.98$ on A and $0.97$ on B1 at the best
    size, but not on those where the operand must be located: $0.73$ on B2 and
    $0.26$ on trees (\Cref{app:fig:capacity}). Replacing RoPE with no positional
    encoding (NoPE) or with FIRE \citep{liFunctionalInterpolationRelative2024}
    gives $0.16$ on B2 and $0.29$ on trees (\Cref{app:fig:positional}), and a
    fixed-depth Transformer stays near chance on every task (\Cref{app:fig:norec}).
    Training four or sixteen times longer gains one depth on trees (ragged, depth $5$: $0.49\to0.63$) but almost nothing at depth $8$ ($0.15\to0.19$). However, it does not reliably help on the scans or close the gap to the convolution on trees ($0.31$ at $16\times$ against $0.40$; \Cref{app:fig:trainbudget}).
    Across all these changes, only the oracle, which is given the operand
    positions, extrapolates on every task.

\section{Operand access improves extrapolation and depth does not}
  \label{sec:diagnosis}

   A failing model may lack either the right operands or enough computation. To distinguish the two,
  we intervene on trained models, varying one while holding the other fixed.

  \subsection{Holding computation fixed: supplying operand positions}
  \label{sec:interventionresults}

  We compare five settings. The \emph{oracle} model is the one of
  \Cref{sec:failure}, trained with the operand mask from the outset. The other
  four start from the same trained base checkpoint: unchanged (\emph{base}),
  with the mask inserted at test time and weights frozen (\emph{+ oracle,
  frozen}), after $50$ further optimization steps under the mask on
  training-range examples (\emph{+ oracle, adapted}), and with each position
  restricted to the $k$ positions it attends to most, with $k$ the size of the
  operand mask at an operation ($2$ for scans, $3$ for trees) (\emph{+ top-$k$,
  frozen}). All four keep the base model's architecture and iteration cap, so
  only which positions are accessible changes. Frozen insertion tests whether
  supplying the syntax is sufficient, adaptation lets the model adjust to the
  new access pattern, and top-$k$ restricts attention to the same number of
  positions without supplying which ones, separating operand identity from
  restricting attention as such. Inserted masks retain RoPE and
    provide no role biases (\Cref{app:interventions}).

\begin{figure}[tp]
  \centering
  \includegraphics[width=0.88\textwidth]{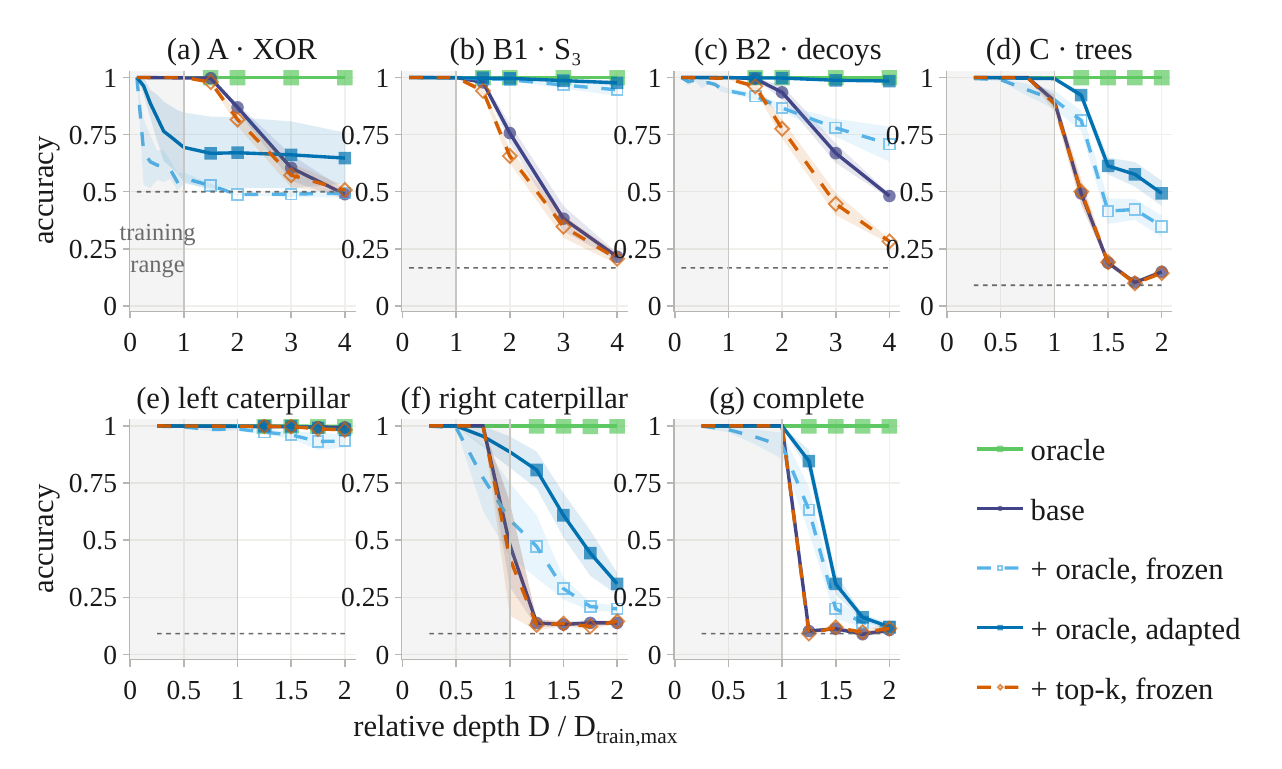}
  \caption{\textbf{Intervening at test-time on operand access improves trained
  models.} Each panel
    compares the base model with the operand mask inserted at test time (frozen)
    or after $50$ training steps (adapted) and with the
    oracle model trained with the mask. Top-$k$ attention keeps as
    many positions as the operand mask but is chosen by the model. Top: the ladder; bottom: the tree
    families, with adaptation fitted on ragged trees only. Scan panels use a
    separate evaluation sample, so base values differ slightly from
    \Cref{fig:main}.}
  \label{fig:intervention}
  \end{figure}

  \Cref{fig:intervention} applies these settings to the base checkpoints. At
  scan depth $32$, frozen insertion raises accuracy from approximately $0.21$
  to $0.95$ on B1 and from $0.47$ to $0.71$ on B2. Furthermore, after $50$
  adaptation steps, both reach approximately $0.98$, close to the oracle
  model. On ragged trees at depth $8$ improvement is partial: $0.15\to0.35\to0.49$. Top-$k$ stays at or below the base level on every task ($0.21$ on B1 at depth $32$), although it keeps as many
  positions as the operand mask. This shows that the gain comes from \emph{which} positions are
  accessible. Restricting attention to the
  model's own choices even lowers B2 from $0.47$ to $0.29$. Restricting attention to the last training-length tokens repairs the scans as well as the mask (B1, depth $32$: $0.95$), since a scan's operand is always recent, but not ragged trees, whose operands must be located ($0.12$; \Cref{app:fig:scans}). Task A behaves
  differently: inserting the true predecessor lowers accuracy within the
  training range, from $1.00$ to $0.56$ at depth $8$, and adaptation recovers
  only $0.70$. This is consistent with the base model solving A by aggregation
  (\Cref{sec:tasks}) instead of retrieving the preceding state. As a consequence,
  supplying that state disrupts it.

  The tree families show where recovery stops (bottom row). On left
  caterpillars, the base model and both operand interventions remain near
  $1.00$. On right caterpillars, whose operand distances were seen in
  training, recovery is strong at depth $5$ ($0.14\to0.47\to0.81$) but weakens
  by depth $8$ ($0.14\to0.20\to0.31$). On complete trees, whose distances were
  not, recovery at depth $5$ ($0.10\to0.63\to0.85$) vanishes by depth $8$,
  where all three settings are near $0.12$. Where the operand mask does not
  repair the model, the test no longer isolates syntax inference: the model's learned computation may not use the operands the mask supplies. Supplying operands
  therefore repairs nearly all of the failure on scans and most of it on
  trees one depth beyond training, but a shrinking share as trees grow
  deeper.

  Longer adaptation separates two limits (\Cref{app:fig:adaptsteps,app:fig:adaptgrid}). On right caterpillars, whose operand distances were seen in training, depth-$8$ accuracy rises from $0.30$ after $50$ steps to $0.88$ after $1{,}000$. On complete trees it reaches $0.29$ after $5{,}000$ steps, against $0.43$ for a model trained with the mask and RoPE but no role labels (\Cref{app:fig:oraclerope}): unseen distances limit what the mask can repair. Ragged trees reach $0.66$, against $0.91$. Without the mask or with a wrong one, ragged trees stay at $0.15$ and $0.12$. The gain therefore comes from the supplied operand positions.

  \subsection{Holding the operand access fixed: adding iterations}
  \label{sec:budget}

\begin{figure}[tp]
  \centering
  \includegraphics[width=0.88\textwidth]{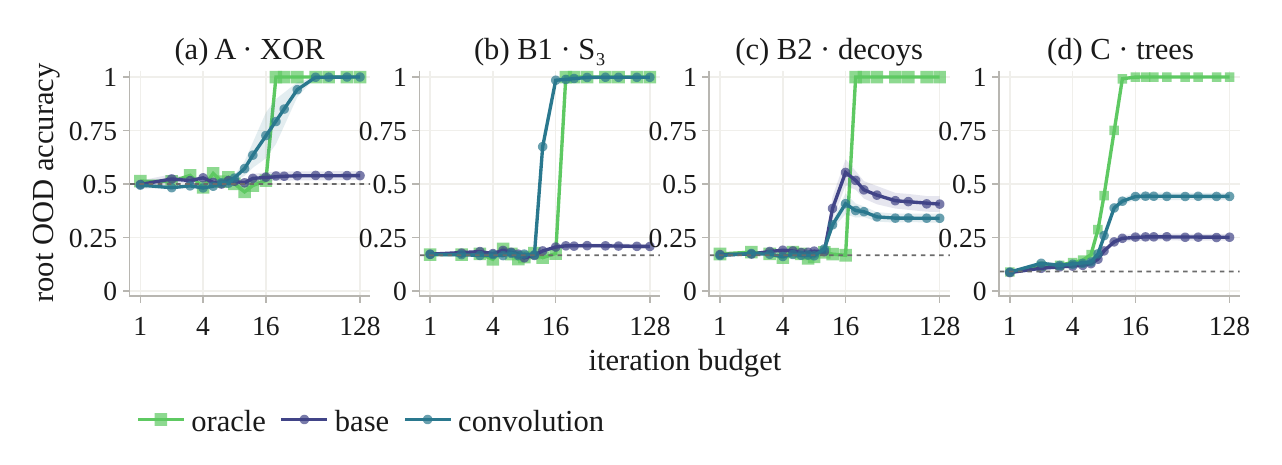}
  \caption{\textbf{More iterations do not restore extrapolation.} Root
  accuracy at the largest tested depth (scans $D=32$, trees averaged over
  depths $5$--$8$) against a fixed iteration budget from $1$ to $128$, with
  adaptive halting disabled. Scan values come from a separate evaluation
  sample, so they differ slightly from \Cref{fig:main}. Bands: $\pm1$ s.e.
  over seeds; dotted lines: chance.}
  \label{fig:budget}
  \end{figure}

  We now keep each trained model unchanged and vary only the number of
  iterations it may run, with adaptive halting disabled. \Cref{fig:budget}
  shows accuracy at the largest tested depth (trees: averaged over depths $5$--$8$) against this budget. Models that extrapolate use the extra iterations: at scan depth $32$ the oracle is at chance with $16$
  iterations and at $1.00$ with $64$. The failing models do not. Their
  accuracy stops rising after about $16$ iterations and stays far below the
  oracle's: on B2 it even falls, for the base model from $0.55$ at $16$
  iterations to $0.41$ at $128$. The same sweep gives $R^\star$, the smallest budget reaching $95\%$ of a
  model's best accuracy at a given depth (\Cref{app:budget}, \Cref{app:fig:rstar}). It grows with
  depth where a model extrapolates (oracle: $5$, $10$ and $20$ iterations at scan depths $8$, $16$
  and $32$) and stops growing where the base model fails. This means that its output stops
  changing after a few iterations, so further iterations cannot help.
  Notably, while additional iterations do not restore extrapolation, supplying the
  operands (\Cref{sec:interventionresults}) largely does.

  \subsection{Remaining Error Decomposition}
  \label{sec:errors}

  We now ask which step of \Cref{sec:framework} fails at each operation. For a wrong operator that does not only propagate a wrong operand, we test (i) operand access by the largest attention any head places on each operand, and (ii) retrieval by a linear probe reading the operands' outputs from its state. If an error passes both, it is (iii) an execution error (error decomposition, \Cref{app:errsplit}). The decomposition assumes that the model computes along the DAG of \Cref{eq:computation}, which perturbation tests support in the training range ($\geq0.92$ on ragged trees; \Cref{app:fig:perturb}). At depth $8$, this still holds on ragged trees but not on complete trees (state swap, P2: $86\%$ vs $45\%$), as expected if operators there do not read their operands.

  \begin{figure}[t]
  \centering
  \includegraphics[width=0.88\textwidth]{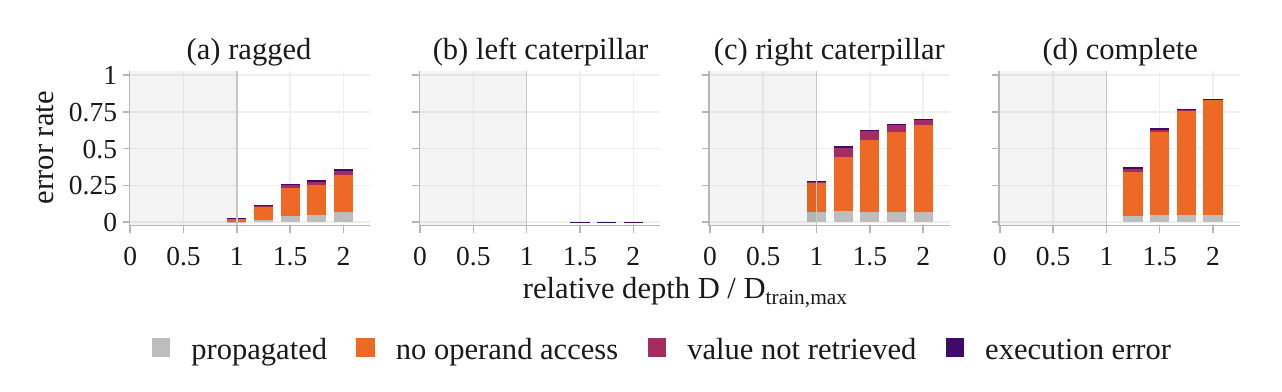}
  \caption{\textbf{Beyond the training range, tree operators fail to access their operands.} Share of operators of the base model that are wrong at each relative depth, split by cause (\Cref{sec:framework}, \Cref{app:errsplit}). Scans and the inserted mask: \Cref{app:fig:errsplitall}. Mean over $5$ seeds.}
  \label{fig:errors}
  \end{figure}

  \Cref{fig:errors} shows the base model on trees. Beyond the training range, almost every error is a missing operand access: at depth $8$, $78\%$ of operators on complete trees and $59\%$ on right caterpillars, against less than $1\%$ execution errors. More specifically, we observe that wrong operators attend elsewhere: on complete trees, $0.94$ of the left-operand head's attention falls on tokens other than their operands and themselves (\Cref{app:fig:attention}). Additionally, their states encode where the left operand lies less often (linear probe: $54\%$ vs $87\%$ for correct operators; ragged, depth $8$; \Cref{app:fig:where}).

  Finally, the learned computation does not use all the operands it is given. With the mask inserted on right caterpillars at depth $8$, missing access falls from $59\%$ to $17\%$ of operators, retrieval errors rise to $16\%$ and execution errors stay at $4\%$, while wrong operators attend like correct ones (\Cref{app:fig:errsplitall,app:fig:attention}). Beyond the training range, syntax inference thus accounts for most tree errors.

\section{Related work}
  \label{sec:related}

  \paragraph{Compositional generalization and binding.}
    \citet{rivelandCompositionalityContinuumPrinciple2026a} identify binding,
    assigning an entity to its role in a larger structure, as a candidate
    mechanism for syntax: a system that has learned which entities fill which
    roles can apply this structure to new inputs. In our tasks, the roles are
    the operands of each operation, and the binding rule assigns them. In practice, models
    often fail on larger compositions: language models fine-tuned on
    multi-step tasks such as multiplication are near perfect in distribution but
    fail on larger problems, even with step-by-step scratchpads
    \citep{dziriFaithFateLimits2023}. The authors attribute this to matching
    subgraphs seen in training, and \citet{zhouWhatAlgorithmsCan2023} conjecture
    that Transformers extrapolate when a short program solves the task at every
    length. Our ladder isolates one ingredient of these failures: within each task the
      operations stay fixed from training to test, and from task to task their
      operands become harder to locate.

    \paragraph{Looped models and generalization.}
    Looped models extrapolate mostly where binding is fixed.
    \citet{fanLoopedTransformersLength2025} choose tasks whose single step has a length-generalizable program and supervise the number of steps. Other successes build the binding rule into the architecture. \citet{movahediFixedPointReasonersStable2026} find a causal convolution
    essential on permutation state tracking, where each step reads the previous
    position. In graph reachability, adjacency masks give each node its
    neighbors, and a model needs $N$ iterations to follow $N$ hops
    \citep{chenThinkingDeeperNot2026}. On our ladder, the convolution and oracle
    models do the same, and extrapolate wherever the structure they build in
    matches the binding rule. However, in real-world tasks, models do not know the binding rule a priori. For example, in
    API tool calling tasks, a call often uses the result of an earlier call. There, looping
    reduces invalid references to earlier results, but only on compositions of
    training size \citep{popescuLoopedLanguageModels2026}. We find that extra computation helps extrapolation only if the binding rule
  learned in training still locates the right operands at test time.

    \paragraph{Locating operands with attention.}
      Transformers learn to bind a variable to its value when the operand is
      named by content, such as a variable name appearing earlier in the
      sequence \citep{wuHowTransformersLearn}. In our tasks, no token names its
      operand: the operand's position must be inferred from the input sequence. Attention can also fail at larger
      sizes because softmax spreads over more tokens
      \citep{velickovicSoftmaxNotEnough}, and boosting attention to the correct
      tokens at test time helps fine-tuned language models extrapolate
      \citep{spiegelAttendPerishBenchmarking2025}. Both accounts predict that
      sharpening a model's own attention should help. Our top-$k$ control tests
      this directly: restricting a frozen model's attention to its own top
      positions leaves extrapolation at or below the base level, whereas
      restricting it to the true operand positions substantially improves it.

\section{Discussion and conclusion}
  \label{sec:discussion}

  \paragraph{Summary.} We introduced a framework that tests why a trained model fails to compose, and applied it to looped Transformers. We asked whether extra recurrent computation is enough to generalize when models must infer the syntax they execute. We show that looped models extrapolate only while each operand lies at a fixed offset from its operation. We further show that supplying the true operand positions substantially improves extrapolation, whereas adding more computational depth does not.

    \paragraph{The remaining gap.} Correct operand access, as shown in \Cref{sec:diagnosis}, does not fully repair
    a model trained without it: recovery after $5{,}000$ adaptation steps is partial on ragged trees and
    small on complete trees at larger depth, where length, operand distance and
    the number of operations grow together. What supplied access can repair therefore depends
    on what the model has learned. The oracle results show that models can
    learn to execute deeper compositions when trained with supplied structure,
    which motivates models whose inferred syntax remains correct as compositions grow.

    \paragraph{Limitations and future work.}
    Our tasks are synthetic, with finite value domains and known reference
    dependencies, and our models remain relatively small. Capacity partly
    mitigates some failures, so we make no asymptotic claim about scale. Mask insertion further changes the recurrent dynamics as well as
      operand access, lowering in-distribution accuracy on A and B2
      (\Cref{app:interventions}), and we did not apply the interventions to chain-of-thought
    models or Huginn. The error decomposition relies on linear probes (\Cref{app:errsplit}). We leave improvements along these lines as future work.

     The distinction between syntax inference and execution arises in ordinary code: to evaluate
    \texttt{c = a * b}, a model must know what multiplication does (execution) and also
    find the most recent lines that assigned \texttt{a} and \texttt{b} (inference). Once
      variables are reassigned, this is B2's rule: the most recent position
      carrying a visible mark. A natural next step is to place such tasks on
      the ladder, by the rule that locates their
    operands, to predict whether a model is likely to extrapolate and which
    architectural change, such as a local convolution or supplied structure,
    it needs. The useful question is then not only how long a model should
    compute, but how it learns which intermediate results to connect, and
    whether those connections remain valid outside the training distribution.

  \subsection*{AI use statement}
  Large language model assistants were used to help implement
  experiment and analysis code, draft cluster scripts, produce figures
  from result files, search and summarize related work, and improve the
  clarity of the manuscript. All research questions, experimental
  designs and interpretations are the authors' own, and the authors take full responsibility for the content of the paper.

  \subsection*{Reproducibility statement}
  Task definitions and reference computations are given in
  \Cref{sec:framework} and \Cref{app:tasks}, including the
  generation of every tree family. Model architecture, training,
  halting, evaluation draws and compute are specified in
  \Cref{app:protocol} and mask construction and adaptation in
  \Cref{app:interventions}. Further comparisons are described in
    Appendices~\ref{app:budget}--\ref{app:flops} and \ref{app:additional}, and the error decomposition in \Cref{app:errsplit}. All data are generated
  online from fixed seeds, and every hyperparameter is set in a
  configuration file.

\subsubsection*{Acknowledgments}
Quentin Guilhot is supported by the Ellison Institute of Technology (EIT) Fundamentals of AI Centre for Doctoral Training (CDT). Experiments reported in this work were supported by computational resources provided by the Ellison Institute of Technology, Oxford.

\bibliography{Looped_Transformer_compgen}

@inproceedings{bansalEndtoendAlgorithmSynthesis2022,
  title = {End-to-End {{Algorithm Synthesis}} with {{Recurrent Networks}}: {{Logical Extrapolation Without Overthinking}}},
  author = {Bansal, Arpit and Schwarzschild, Avi and Borgnia, Eitan and Emam, Zeyad and Huang, Furong and Goldblum, Micah and Goldstein, Tom},
  booktitle = {Advances in {{Neural Information Processing Systems}}},
  volume = {35},
  year = {2022}
}

@article{bussOptimalParallelAlgorithm1992,
  title = {An {{Optimal Parallel Algorithm}} for {{Formula Evaluation}}},
  author = {Buss, Samuel R. and Cook, Stephen A. and Gupta, Arvind and Ramachandran, Vijaya},
  year = {1992},
  journal = {SIAM Journal on Computing},
  volume = {21},
  number = {4},
  pages = {755--780}
}

@misc{chenThinkingDeeperNot2026,
  title = {Thinking {{Deeper}}, {{Not Longer}}: {{Depth-Recurrent Transformers}} for {{Compositional Generalization}}},
  author = {Chen, Hung-Hsuan},
  howpublished = {arXiv preprint arXiv:2603.21676v1},
  year = {2026}
}

@inproceedings{dziriFaithFateLimits2023,
  title = {Faith and {{Fate}}: {{Limits}} of {{Transformers}} on {{Compositionality}}},
  author = {Dziri, Nouha and Lu, Ximing and Sclar, Melanie and Li, Xiang Lorraine and Jiang, Liwei and Lin, Bill Yuchen and West, Peter and Bhagavatula, Chandra and Le Bras, Ronan and Hwang, Jena D. and Sanyal, Soumya and Welleck, Sean and Ren, Xiang and Ettinger, Allyson and Harchaoui, Zaid and Choi, Yejin},
  booktitle = {Advances in {{Neural Information Processing Systems}}},
  volume = {36},
  year = {2023}
}

@inproceedings{fanLoopedTransformersLength2025,
  title = {Looped {{Transformers}} for {{Length Generalization}}},
  author = {Fan, Ying and Du, Yilun and Ramchandran, Kannan and Lee, Kangwook},
  booktitle = {International {{Conference}} on {{Learning Representations}}},
  year = {2025}
}

@inproceedings{geipingScalingTestTimeCompute2025,
  title = {Scaling up {{Test-Time Compute}} with {{Latent Reasoning}}: {{A Recurrent Depth Approach}}},
  author = {Geiping, Jonas and McLeish, Sean and Jain, Neel and Kirchenbauer, John and Singh, Siddharth and Bartoldson, Brian R. and Kailkhura, Bhavya and Bhatele, Abhinav and Goldstein, Tom},
  booktitle = {Advances in {{Neural Information Processing Systems}}},
  volume = {38},
  year = {2025}
}

@inproceedings{liFunctionalInterpolationRelative2024,
  title = {Functional {{Interpolation}} for {{Relative Positions Improves Long Context Transformers}}},
  author = {Li, Shanda and You, Chong and Guruganesh, Guru and Ainslie, Joshua and Ontanon, Santiago and Zaheer, Manzil and Sanghai, Sumit and Yang, Yiming and Kumar, Sanjiv and Bhojanapalli, Srinadh},
  booktitle = {International {{Conference}} on {{Learning Representations}}},
  year = {2024}
}

@inproceedings{liuTransformersLearnShortcuts2022,
  title = {Transformers {{Learn Shortcuts}} to {{Automata}}},
  author = {Liu, Bingbin and Ash, Jordan T. and Goel, Surbhi and Krishnamurthy, Akshay and Zhang, Cyril},
  booktitle = {International {{Conference}} on {{Learning Representations}}},
  year = {2023}
}

@article{merrillParallelismTradeoffLimitations2023a,
  title = {The {{Parallelism Tradeoff}}: {{Limitations}} of {{Log-Precision Transformers}}},
  author = {Merrill, William and Sabharwal, Ashish},
  year = {2023},
  journal = {Transactions of the Association for Computational Linguistics},
  volume = {11},
  pages = {531--545}
}

@misc{movahediFixedPointReasonersStable2026,
  title = {Fixed-{{Point Reasoners}}: {{Stable}} and {{Adaptive Deep Looped Transformers}}},
  author = {Movahedi, Sajad and Milovanovi{\'c}, Vera and Feigin, Shlomo Libo and Theus, Alexander and Hofmann, Thomas and Boeva, Valentina and Rusch, T. Konstantin and Orvieto, Antonio},
  howpublished = {arXiv preprint arXiv:2606.18206},
  year = {2026}
}

@misc{popescuLoopedLanguageModels2026,
  title = {Looped {{Language Models Improve Compositional Tool Calling}}},
  author = {Popescu, Andrei Cristian and Borde, Haitz S{\'a}ez de Oc{\'a}riz and Li{\`o}, Pietro},
  howpublished = {arXiv preprint arXiv:2608.18171},
  year = {2026}
}

@article{rivelandCompositionalityContinuumPrinciple2026a,
  title = {The Compositionality Continuum as a Principle for Studying the Neural Basis of Intelligence},
  author = {Riveland, Reidar and Pouget, Alexandre and Driscoll, Laura},
  year = {2026},
  journal = {Nature Neuroscience},
  volume = {29},
  number = {9},
  pages = {2067--2080}
}

@inproceedings{saunshiReasoningLatentThoughts2025,
  title = {Reasoning with {{Latent Thoughts}}: {{On}} the {{Power}} of {{Looped Transformers}}},
  author = {Saunshi, Nikunj and Dikkala, Nishanth and Li, Zhiyuan and Kumar, Sanjiv and Reddi, Sashank J.},
  booktitle = {International {{Conference}} on {{Learning Representations}}},
  year = {2025}
}

@inproceedings{schugDiscoveringModularSolutions2023,
  title = {Discovering Modular Solutions That Generalize Compositionally},
  author = {Schug, Simon and Kobayashi, Seijin and Akram, Yassir and Wo{\l}czyk, Maciej and Proca, Alexandra and {von Oswald}, Johannes and Pascanu, Razvan and Sacramento, Jo{\~a}o and Steger, Angelika},
  booktitle = {International {{Conference}} on {{Learning Representations}}},
  year = {2024}
}

@misc{spiegelAttendPerishBenchmarking2025,
  title = {Attend or {{Perish}}: {{Benchmarking Attention}} in {{Algorithmic Reasoning}}},
  author = {Spiegel, Michal and {\v S}tef{\'a}nik, Michal and Kadl{\v c}{\'i}k, Marek and Kucha{\v r}, Josef},
  howpublished = {arXiv preprint arXiv:2503.01909},
  year = {2025}
}

@article{suRoFormerEnhancedTransformer2023,
  title = {{{RoFormer}}: {{Enhanced Transformer}} with {{Rotary Position Embedding}}},
  author = {Su, Jianlin and Ahmed, Murtadha and Lu, Yu and Pan, Shengfeng and Bo, Wen and Liu, Yunfeng},
  journal = {Neurocomputing},
  volume = {568},
  pages = {127063},
  year = {2024}
}

@misc{tangImportanceTaskComplexity2025,
  title = {On the {{Importance}} of {{Task Complexity}} in {{Evaluating LLM-Based Multi-Agent Systems}}},
  author = {Tang, Bohan and Liang, Huidong and Jiang, Keyue and Dong, Xiaowen},
  howpublished = {arXiv preprint arXiv:2510.04311},
  year = {2025}
}

@inproceedings{velickovicSoftmaxNotEnough,
  title = {Softmax Is Not {{Enough}} (for {{Sharp Size Generalisation}})},
  author = {Veli{\v c}kovi{\'c}, Petar and Perivolaropoulos, Christos and Barbero, Federico and Pascanu, Razvan},
  booktitle = {Proceedings of the 42nd {{International Conference}} on {{Machine Learning}}},
  series = {Proceedings of Machine Learning Research},
  volume = {267},
  pages = {61190--61211},
  year = {2025}
}

@inproceedings{wuHowTransformersLearn,
  title = {How {{Do Transformers Learn Variable Binding}} in {{Symbolic Programs}}?},
  author = {Wu, Yiwei and Geiger, Atticus and Milli{\`e}re, Rapha{\"e}l},
  booktitle = {Proceedings of the 42nd {{International Conference}} on {{Machine Learning}}},
  series = {Proceedings of Machine Learning Research},
  volume = {267},
  pages = {67284--67299},
  year = {2025}
}

@inproceedings{zhouWhatAlgorithmsCan2023,
  title = {What {{Algorithms}} Can {{Transformers Learn}}? {{A Study}} in {{Length Generalization}}},
  author = {Zhou, Hattie and Bradley, Arwen and Littwin, Etai and Razin, Noam and Saremi, Omid and Susskind, Joshua M. and Bengio, Samy and Nakkiran, Preetum},
  booktitle = {International {{Conference}} on {{Learning Representations}}},
  year = {2024}
}
\bibliographystyle{iclr2027_conference}

\clearpage
\appendix
\counterwithin{figure}{section}
  \counterwithin{table}{section}
  \crefalias{section}{appendix}
  \crefalias{subsection}{appendix}

\section{Task generation and reference computations}
  \label{app:tasks}

  \paragraph{Scans.}
  BOS supplies the initial state: $0$ for A and the identity permutation
  for B1 and B2. Permutations are represented by their images, with
  $(p\circ q)[k]=p[q[k]]$. In B2, token identity indicates whether an
  element is counted. Before each counted element, including the first,
  we insert $u\sim\mathcal U\{1,2,3\}$ decoys, independently valued
  uniformly in $S_3$. The previous counted state is therefore two to
  four positions earlier. A batch shares a decoy layout, with independently
  sampled values. Decoys receive no supervision and are excluded from
  evaluation. An adjacent scan that treats them as identity updates is
  also a valid solution.

  \paragraph{Trees.}
  Leaves are uniform in $\mathbb Z_{11}$ and operators are uniform in
  $\{+,-,\times\}$. To generate a tree of depth $D$, one branch is
  forced to reach $D$. The direction is chosen uniformly at each level.
  Other eligible nodes expand with probability $p$. Training draws
  $p\sim\mathcal U(0.2,1)$ per batch. Ragged evaluation fixes $p=0.5$.
  To avoid padding, examples in a batch share a shape but have independent values and
  operators. Every operator is supervised with
  its subtree value.

  \paragraph{Recovering postfix operands.}
  Let $h(j)$ be the stack height after token $j$:
  \begin{equation}
   h(0)=0,\qquad
   h(j)=h(j-1)+
   \begin{cases}
    1,&x_j\text{ is a leaf},\\
    -1,&x_j\text{ is a binary operator}.
   \end{cases}
   \label{app:eq:height}
  \end{equation}
  For an operator at position $i$,
  \begin{equation}
   b_2(i)=i-1,\qquad b_1(i)=\max\{j<i:h(j)=h(i)\}.
   \label{app:eq:binding}
  \end{equation}
  The right subtree $b_2(i)$ ends immediately before its operator. After the
  left subtree ends, the stack is at height $h(i)$. Processing the right
  subtree keeps it strictly above this height until the operator at $i$.
  The left root $b_1(i)$ is therefore the most recent earlier match.
  For example,
  \[
   x=(3,5,+,9,2,-,\times),\qquad h=(1,2,1,2,3,2,1).
  \]
  At position $7$, the operand roots are $3$ and $6$, with values
  $8$ and $7$. The result is $1$ modulo $11$.

  \paragraph{Tree families.}
  Left and right caterpillars have, respectively, a leaf as the right
  and left child of each internal node. Complete trees have equally
  deep subtrees at every internal node.
  \begin{table}[h]
  \caption{Postfix structure at depth $D\geq1$, measured in internal
  nodes along the longest path. Left offset is $i-b_1(i)$.}
  \centering\small
  \vspace{1em}
  \begin{tabular}{lrrrr}
  \toprule
  Family & Operations & Tokens & Max. height & Max. left offset\\
  \midrule
  Left caterpillar & $D$ & $2D+1$ & $2$ & $2$\\
  Right caterpillar & $D$ & $2D+1$ & $D+1$ & $2D$\\
  Complete & $2^D-1$ & $2^{D+1}-1$ & $D+1$ & $2^D$\\
  \bottomrule
  \end{tabular}
  \label{app:tab:families}
  \end{table}
  Training depth $D\leq4$ bounds the input length by $31$ tokens, stack height by $5$,
  and left offset by $16$. At $D=8$, right caterpillars exceed this height
  but remain within the offset bound. This is not the case for complete trees, that reach $511$ tokens
  and offset $256$. These bounds describe possible training examples,
  not their frequency. Left and right caterpillars are equally frequent
  in training, since the direction of the forced branch is uniform.

  \paragraph{Execution with supplied dependencies.}
  \label{app:execution}
  If leaves and node $0$ are available initially, each update evaluates every
    node whose ordered operands are available, and completed values are
    preserved, then a depth-$D$ DAG is evaluated in at most $D$ updates.
  Indeed, an update extends the evaluated set from depth $r$ to depth
  $r+1$. This is a however not a lower bound, but a sufficient schedule: alternative
  algorithms can use parallel shortcuts
  \citep{liuTransformersLearnShortcuts2022}. We distinguish reference
  depth $D$ from recurrent iterations $R$ (of the model solving the task).

  \section{Model and experimental protocol}
  \label{app:protocol}

  \paragraph{Backbone.}
  The small recurrent models follow     
    \citet{movahediFixedPointReasonersStable2026}. FPRM applies a depth-wise
    convolution at the start of every loop in all its experiments, but our base
    model omits it. The convolutional variant, however, uses one in place of RoPE
    (\Cref{app:tab:arms}). Inputs sum type and
  value embeddings. Each layer uses causal attention and a SwiGLU MLP,
  both with pre-RMSNorm. A final RMSNorm and a shared linear head predict
  values at every position. For a block of $L$ layers, residual
  sub-updates and input re-injection are
  \begin{align}
   z&\leftarrow a_1z+b_1 f(\operatorname{RMSNorm}(z)),
   \label{app:eq:subupdate}\\
   z^{(r+1)}&=a_2z_{\mathrm{block}}+b_2E(x),\qquad
   b_2=1-a_2a_1^{2L},\qquad
   b_1=\frac{b_2(1-a_1)}{1-a_1^{2L}}.
   \label{app:eq:scaling}
  \end{align}
  The learned coefficients $a_1,a_2\in(0,1)$ are initialized at $0.75,0.25$ and
  the initial state is sampled independently from the input as $z^{(0)}\sim\mathcal N(0,0.5^2I)$, following the practice from \cite{movahediFixedPointReasonersStable2026}.

  \begin{table}[h]
  \caption{Base configuration. Convolutional and oracle variants differ
  by fewer than $1{,}000$ parameters. Data are generated online, with
  depth sampled uniformly each step. All runs use the final checkpoint.}
  \centering\small
  \vspace{1em}
  \begin{tabular}{@{}lp{.55\linewidth}@{}}
  \toprule
  Setting & Value\\
  \midrule
  Layers / heads / hidden width / MLP width & $2$ / $4$ / $128$ / $512$\\
  RoPE parameters: A / B1--B2 / C & $526{,}852$ / $528{,}648$ / $528{,}397$\\
  Optimizer & AdamW, $\beta=(0.9,0.95)$\\
  Learning rate / weight decay / gradient clip & $3\times10^{-4}$ / $0.01$ / norm $1.0$\\
  Schedule & $1{,}000$ warm-up steps, cosine decay to zero\\
  Scans: training depths / steps / batch / seeds & $1$--$8$ / $40{,}000$ / $64$ / $3$\\
  Trees: training depths / steps / batch / seeds & $1$--$4$ / $20{,}000$ / $256$ / $5$\\
  \bottomrule
  \end{tabular}
  \label{app:tab:training}
  \end{table}

  \paragraph{Training and stopping.}
  Scans use $n\sim\mathcal U\{0,\ldots,16\}$ iterations without tracking the gradients,
  followed by four tracked iterations. The loss is the cross-entropy at the
  labeled positions in the final step
  \citep{bansalEndtoendAlgorithmSynthesis2022}. The labeled positions are every counted scan state (decoys excluded) and
  every tree operator. Leaves are unlabeled.
  Trees use adaptive halting in windows of eight iterations: subtree
  loss is applied at each boundary, states are detached between windows,
  and gradients are averaged over windows.
  At evaluation, looped models use the adaptive halting rule below, except in
  the fixed-budget sweep (\Cref{app:budget}). We denote by $F$ the recurrent update, i.e $F(z) = F_\theta(z,E(x))$. The coefficients $a_1,b_1,a_2,b_2$ define the
  recurrent map
  $F_\theta$. The adaptive procedure additionally uses a damping
  factor $\eta$ to control the step towards its proposed next
  state. Unlike the learned residual coefficients, $\eta$ is
  adjusted during iteration: damping preserves the map's fixed
  points. Evaluation (and tree training) uses damped updates $z\leftarrow\eta F(z)+(1-\eta)z$ and halt when
  \begin{equation}
   \max_{q\in\mathrm{batch}}
   \frac{\|z_q-F(z_q)\|_\infty}{\|F(z_q)\|_\infty}<0.1,
   \label{app:eq:halting}
  \end{equation}
  or after $128$ iterations. Damping starts at $\eta=1$ and is multiplied
  by $0.9$ after five non-improving steps, following the FPRM defaults.

  \paragraph{Evaluation.}
  \label{app:evaluation}
  Root accuracy measures the final counted scan state or final postfix
  value. Chance-level root accuracy is $0.5$, $0.17$, and $0.09$ for A, B1--B2,
  and C. Curves show means and one standard error across training seeds.
  \Cref{app:tab:evaluation} specifies the evaluation draws.
  \begin{table}[h]
  \caption{Main scans use shared evaluation seeds. Scan interventions
  use each run's evaluation seed. Trees use shared seeds. Scan depths
  are $1$--$8$, $12$, $16$, $24$, $32$; tree depths are $1$--$8$.}
  \vspace{1em}
  \centering\small
  \begin{tabular}{@{}lp{.64\linewidth}@{}}
  \toprule
  Comparison & Samples per depth and training seed\\
  \midrule
  Main scans & $1{,}024$ examples; one initial state per example.
  For B2: $4$ layouts $\times256$ examples.\\
  Scan interventions & $512$ examples; for B2: $4$ layouts
  $\times128$ examples. Conditions use identical examples and states.\\
  Trees & $16$ shapes $\times16$ contents $\times2$ initial states;
  shape fixed for deterministic families. Main and intervention
  comparisons use identical draws.\\
  \bottomrule
  \end{tabular}
  \label{app:tab:evaluation}
  \end{table}
  The different scan draws explain small baseline differences between
  Figures~\ref{fig:main} and~\ref{fig:intervention}.

  \paragraph{Compute and selection.}
  Optimization settings are fixed across corresponding variants and
  sizes, without a hyperparameter search. Selected-budget comparisons
  use separate selection and scoring splits. Huginn's depth-specific
  procedure is given in \Cref{app:huginn}. GPU jobs use one
  H100 80GB. Separate scan interventions and some evaluations use CPUs.
  The broader project used approximately $950$ GPU-hours, which includes the
  failed and superseded runs.

  \paragraph{Architectural variants.}
  \Cref{app:tab:arms} distinguishes positional information from
  supplied dependencies. The convolution is causal, depthwise, and
  left-padded, with kernel size three. It is applied before each
  repeated block as $z\leftarrow z+\operatorname{conv}(z)$. A further control is provided in \Cref{app:fig:conv4} to test the impact of changing the kernel size.
  \begin{table}[h]
  \caption{Oracles are trained from scratch. The tree oracle supplies
  operand roles and removes RoPE. Therefore, it is a structured execution
  control and not only a mask-only modification of the base model.}
  \vspace{1em}
  \centering\small
  \begin{tabular}{@{}p{.23\linewidth}p{.19\linewidth}p{.51\linewidth}@{}}
  \toprule
  Variant & Position in attention & Access and additional structure\\
  \midrule
  Base (RoPE) & Token-index RoPE & Causal attention\\
  Convolution & None & Causal attention; in-loop convolution\\
  Scan oracle & RoPE & Self and previous counted state\\
  Tree oracle & None & Self and operand roots; learned per-head edge-role biases\\
  Inserted mask & Retained RoPE & Self and operands; no added parameters or role labels\\
  Inserted top-$k$ & Retained RoPE & The $k$ highest-scoring positions of each query, chosen by the model; no mask\\
  \bottomrule
  \end{tabular}
  \label{app:tab:arms}
  \end{table}

  \subsection{Operand order and RoPE}
  \label{app:oracle}

  \paragraph{Operand order.}
  The operand mask (\Cref{eq:mask}) gives a tree operator the positions of
  its operands, but not which is left and which is right, and subtraction
  depends on the order. With RoPE, relative position recovers the order:
  $b_2(i)=i-1$ is always adjacent and $b_1(i)$ lies further back. Without a
  positional term the two operands are interchangeable, so the tree oracle
  adds one learned scalar per head for each edge role (self, left operand,
  right operand) to the attention logits. However, scan oracles only keep RoPE and need no role (a scan position has a single
  operand).

\begin{figure}[H]
  \centering
  \includegraphics[width=0.88\textwidth]{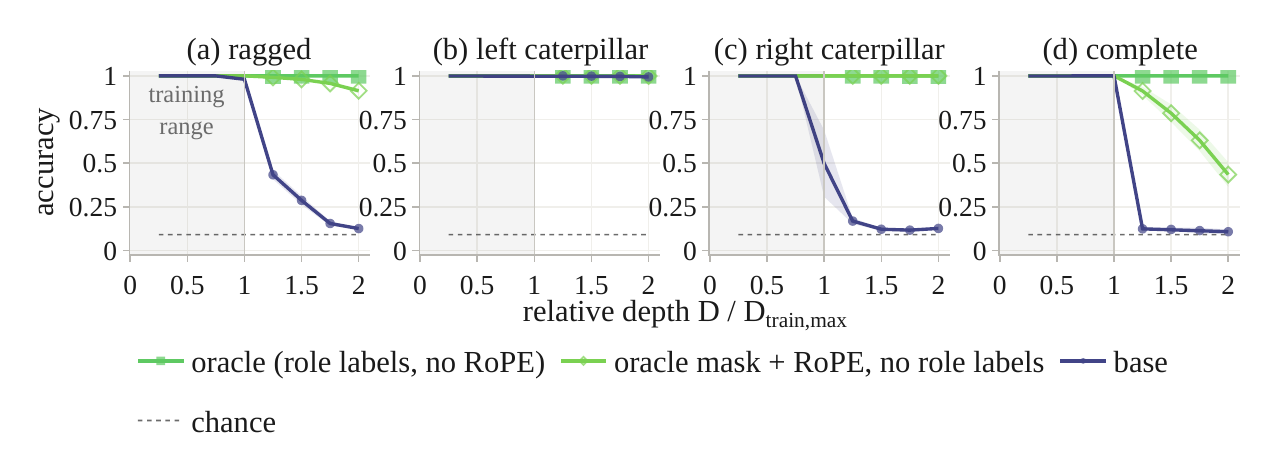}
  \caption{\textbf{Tree oracle with RoPE and no role labels.} The operand
  mask with RoPE, the role-labeled oracle without RoPE, and the base model,
  on the four tree families. Accuracy at the budget selected on a held-out
  split: base values differ slightly from \Cref{fig:main}.}
  \label{app:fig:oraclerope}
  \end{figure}

  \paragraph{RoPE.}
  A separate five-seed control keeps RoPE and trains with the operand mask
  alone, without role biases (\Cref{app:fig:oraclerope}). Given the operands,
  RoPE handles every structure whose offsets were seen in training: the
  control stays at $1.00$ on right caterpillars through depth $8$, where the
  base model falls to $0.13$, and the scan oracle keeps RoPE and reaches
  $1.00$ at depth $32$. It fails only far beyond the training offsets: on
  complete trees it falls from $0.91$ at depth $5$ to $0.43$ at depth $8$,
  where left offsets reach $256$ against at most $16$ in training
  (\Cref{app:tab:families}). We chose in the main text to represent the main tree oracle that replaces RoPE
  with role biases, so that it tests execution instead of RoPE
  extrapolation. The two oracles thus differ in both positional encoding and
  role information. 
  
  Removing RoPE does not remove the base model's failure. The convolutional model has no positional term in
  attention, yet on right caterpillars it falls from $1.00$ at depth $4$ to
  $0.12$ at depth $8$, and NoPE and FIRE also fail (\Cref{app:other}). Unseen RoPE offsets therefore cannot explain the failure. With RoPE and no role labels, unseen offsets limit instead how much an inserted mask can repair on complete trees
  (\Cref{app:fig:adaptsteps}).

  \subsection{Error decomposition}
  \label{app:errsplit}

  \paragraph{Notation.} Each model runs until it halts, at state $z^\star$. One further application
  of the block gives, at each operator $u$, its state $z_u$ entering the MLP and its attention
  weights $\alpha^{\ell h}_{uj}$ (layer $\ell$, head $h$). We write
  \[
   A_u(j)=\max_{\ell,h}\alpha^{\ell h}_{uj},\qquad
   \bar y_u=f_{x_u}\bigl(v_{x_u};\hat y_{b_1(u)},\ldots,\hat y_{b_a(u)}\bigr),
  \]
  where a leaf operand gives its value: $\bar y_u$ is what $u$ outputs if it computes correctly
  from its operands' outputs. Trees use the draws of \Cref{app:tab:evaluation} while scans use $8$
  draws of $32$ examples and $2$ initial states per depth.

  \paragraph{Error causes.} A wrong operator ($\hat y_u\neq o_u$) gets the first cause that holds
  (\Cref{fig:errors,app:fig:errsplitall}):
  \begin{itemize}[leftmargin=*,nosep]
   \item \emph{propagated}: $\hat y_u=\bar y_u$.
   \item (i) \emph{no operand access}: $A_u(b_k(u))<\tau$ for some $k$, with $\tau$ the $5$th
   percentile of $A_u(b_k(u))$ over correct training-range operators of the same checkpoint
   ($0.66$--$0.71$ for left operands of trees).
   \item (ii) \emph{value not retrieved}: $g_k(z_u)\neq\hat y_{b_k(u)}$ for some $k$, where $g_k$ is a
   linear probe for operand role $k$ (multinomial logistic regression on standardised states of
   training-range operators. We do a $80/20$ split, and the held-out accuracy is $0.96$--$1.00$.
   \item (iii) \emph{execution error}: otherwise. Every operand is accessed and decoded, yet
   $\hat y_u\neq\bar y_u$.
  \end{itemize}
  Each wrong operator gets exactly one cause. The causes are steps of \Cref{eq:computation}. We do not claim that they are a proof of mechanism. They are instead operational tests of each step. Other
  common causes of errors can be projected on this list. For instance, diffuse attention is (i) if
  no head reaches $\tau$ on the operand and (ii) if one does but the value is lost. Another example
  could be a strong attention to a wrong token, which is (i). A value encoded non-linearly is (ii),
  an error of the output head is (iii) etc. We identify some biases with our approach:
  \begin{itemize}[leftmargin=*,nosep]
   \item A local error equals $\bar y_u$ by chance (about $1/10$ on trees, $1/5$ on $S_3$) and
   counts as propagated.
   \item (i) has a $5\%$ false-positive rate by construction.
   \item The linear probe makes (ii) an upper bound and (iii) a lower bound.
  \end{itemize}
  Excluded: task A (with binary values, every wrong output with a wrong operand is propagated),
  the convolution (its access is not through attention), the oracles (no errors on these draws),
  and computation that does not follow the DAG, which the perturbation tests below check.

  \paragraph{Attention split.} For \Cref{app:fig:attention}, the left-operand head is the
  $(\ell,h)$ with the largest mean $\alpha^{\ell h}_{u\,b_1(u)}$ on training-range trees. At depth
  $8$, its attention is split into $u$, $b_1(u)$, $b_2(u)$ and all other tokens, and averaged over
  correct operators and over operators with a local error.

  \paragraph{Perturbations.} Under \Cref{eq:computation}, $\hat y_u$ depends on the input only
  through its operands' outputs, and the output $\hat y_c$ of an operand only on the leaves $L(c)$
  of its subtree. Let $c=b_1(u)$ and let $x'$ be the input $x$ with $L(c)$ resampled, shape
  fixed. Three properties follow, one per row of \Cref{app:fig:perturb}:
  \begin{enumerate}[label=(P\arabic*),leftmargin=*,nosep]
   \item \emph{Leaves}: run on $x'$, $\hat y_u(x')=o_u(x')$ (among $u$ with $c$ correct on $x'$
   and a changed target).
   \item \emph{State}: run on $x$ with $z^\star_c$ held at $z^\star_c(x')$ before each of
   $\max(8,K)$ further iterations, $K$ the model's halting count:
   $\hat y_u=f_{x_u}(v_{x_u};\hat y_c(x'),\hat y_{b_2(u)}(x))$ (same selection);
   \item \emph{Outside}: with the leaves outside $L(u)$ resampled, $\hat y_u$ is unchanged.
  \end{enumerate}
  Each test uses the root and three random operators per shape, correct before the change. In
  the training range the base model satisfies all three on ragged trees (P1, P3: $\geq0.99$; P2:
  $0.92$--$0.94$). P2 is the weakest test: within each iteration the block's first layer updates
  $z_c$ from $c$'s unchanged inputs. The swap is therefore partial. Even the trained oracle passes only
  $0.66$--$0.80$, and iterating with nothing replaced leaves $\geq0.87$ of outputs unchanged. Each
  model is therefore compared with its own training range.

  \paragraph{Offset probe.} For \Cref{app:fig:where}, a multinomial logistic regression reads the
  offset $u-b_1(u)$ from $z^\star_u$. It is fitted on training-range ragged trees of the base model
  (held-out accuracy $0.98$) and scored separately on correct and wrong operators, propagated
  errors included. It can only name offsets present in its fitting draws. Operators with another
  offset, including offsets that training allows (right caterpillars), are reported separately.
  The trained oracle, given its operands, encodes the offset less ($0.65$, ragged, depth $8$). We can interpret this as the offset code being part of how the base model finds operands and not a by-product of accuracy.

  \section{Test-time interventions}
  \label{app:interventions}

  \paragraph{Operand mask and top-$k$.}
  The operand mask (\Cref{eq:mask}) is defined as
  \begin{equation}
   \mathcal M_i=
   \begin{cases}
    \{i,b(i)\},&i\text{ is a counted scan position},\\
    \{i,b_1(i),b_2(i)\},&i\text{ is a tree operator},\\
    \{i\},&i\text{ is BOS, a decoy, or a leaf}.
   \end{cases}
   \label{app:eq:mask}
  \end{equation}
  Disallowed logits are set to $-\infty$ before softmax in every head,
  layer, and iteration. Insertions retain the checkpoint's RoPE. The operand mask is
  fixed across iterations and initial-state draws. All intervention
  conditions are evaluated on paired examples and states. Top-$k$ applies no mask: in every head, layer and iteration, each query keeps
  its $k$ highest-scoring positions among itself and earlier positions under the checkpoint's own scores,
  with the softmax taken over those alone ($k=2$ for scans, $3$ for trees, the
  size of the correct mask at an operation. It is fewer where fewer exist). Weights are
  unchanged.

  \paragraph{Adaptation.}
  Adaptation under the operand mask starts from a checkpoint copy
  with a fresh AdamW state. It uses $50$ steps, learning rate
  $3\times10^{-5}$, weight decay $0.01$, and gradient clipping at $1$.
  Scans use depths $1$--$8$ and batch size $128$. Trees use ragged
  examples at depths $1$--$4$, $p=0.5$, and batch size $64$.
  Subtree or scan-state loss is differentiated through the full
  evaluation trajectory, unlike the truncated initial training.
  Each tree model is adapted once, then evaluated on all families.
  \textbf{No evaluation examples enter adaptation}. \Cref{app:fig:adaptsteps,app:fig:adaptgrid} extend this adaptation to $5{,}000$ steps on every task, read after $0$, $50$, $200$, $1{,}000$ and $5{,}000$ steps, with two controls under the same optimizer settings and data: no mask, and a wrong mask that keeps each row's number of edges but points them at other earlier tokens.

  \paragraph{Interventions experiments.}
    The interventions of \Cref{sec:interventionresults} show that which
    positions a model can attend to causally affects its accuracy. They do not
    show how the model locates operands internally: the mask also changes how
    attention weights are normalized and how the recurrent state evolves.
    Inserting the mask can also lower accuracy within the training range, on
    B2 ($0.94$ at depth $8$) and notably on A ($0.56$;
    \Cref{fig:intervention}). Part of what adaptation repairs is therefore this
    mismatch between the learned computation and the new mask, not only the
    extrapolation failure. \Cref{sec:errors} and \Cref{app:errsplit} measure, at each operator, which step fails, with and without the inserted mask.

  \section{Additional experimental controls}
  \label{app:controls}

  Each control changes one aspect of the base model and is read beyond the
  training range, as in \Cref{app:tab:controls}: scans at depth $32$, trees
  averaged over depths $5$--$8$. Scan models use three seeds and tree models
  five, unless stated otherwise.

  \begin{table}[h]
  \caption{\textbf{Controls.} Root accuracy beyond the training range (scans at
  depth 32, trees averaged over depths 5--8). Rows are grouped by what differs from the base model. CoT, Huginn and the
  tree oracle differ in more than one aspect (\Cref{sec:failure}). $^{a}$Trees: best fixed budget in 1--128. $^{b}$Best fitting
  size: convolution on A, B1 not scaled. $^{c}$Pretrained 3.5B model, LoRA on
  our trees. $^{d}$One size (1.05M). $^{e}$Same configuration, own cosine schedule ($16\times$ trees,  $3$ seeds) (\Cref{app:fig:trainbudget}). --: not run.} 
  \vspace{1em}
  \centering\small
  \begin{tabular}{@{}llcccc@{}}
    \toprule
    Changed    & Model                  & A    & B1   & B2   & C    \\
    \midrule
    --         & Base                   & 0.53 & 0.20 & 0.43 & 0.23 \\
    \midrule
    Iterations & more iterations$^{a}$    & 0.54 & 0.21 & 0.41 & 0.25 \\
    \midrule
    Capacity   & Base, best size$^{b}$  & 0.98 & 0.97 & 0.73 & 0.26 \\
               & Conv., best size$^{b}$ & 1.00 & 1.00 & 0.85 & 0.40 \\
    \midrule
    Training & Base, $4\times$ steps$^{e}$  & 0.52 & 0.17 & 0.48 & 0.27 \\
                   & Base, $16\times$ steps$^{e}$ & 0.50 & 0.17 & 0.18 & 0.31 \\
    \midrule
    Position   & No positional term     & 0.47 & 0.17 & 0.16 & 0.29 \\
               & FIRE                   & 0.52 & 0.17 & 0.16 & 0.29 \\
    \midrule
    Recurrence & Fixed depth$^{b}$      & 0.52 & 0.18 & 0.18 & 0.14 \\
               & CoT trace$^{d}$        & --   & --   & --   & 0.23 \\
               & Huginn, LoRA$^{c}$     & --   & --   & --   & 0.31 \\
    \midrule
    Access     & Oracle                 & 1.00 & 1.00 & 1.00 & 1.00 \\
    \midrule
               & Chance                 & 0.50 & 0.17 & 0.17 & 0.09 \\
    \bottomrule
  \end{tabular}
  \label{app:tab:controls}
  \end{table}

  \subsection{Recurrent budget}
  \label{app:budget}
  \Cref{fig:budget} is read off a fixed-budget sweep: every checkpoint is run
  with adaptive halting disabled at each of $18$ budgets from $1$ to $128$, on
  an evaluation sample separate from that of the main text. On the scans at
  depth $32$, the oracle is at chance up to $16$ iterations and at $1.00$ from
  $64$. The base model stops improving by $16$ iterations on A and B1 ($0.54$
  and $0.21$ at $128$). On B2 it peaks at $0.55$ at $16$ iterations and
  declines to $0.41$ at $128$, and the convolution from $0.41$ to $0.34$. On
  trees, all models saturate by $16$ iterations: the oracle reaches $1.00$,
  while the base and convolutional models plateau near $0.25$ and $0.44$.
  Separately, the scan checkpoints were run with the loop fixed at $128$ and
  $512$ iterations. These differ from adaptive halting by at most $0.02$ and
  from each other by at most $0.01$.

\begin{figure}[h]
  \centering
  \includegraphics[width=0.88\textwidth]{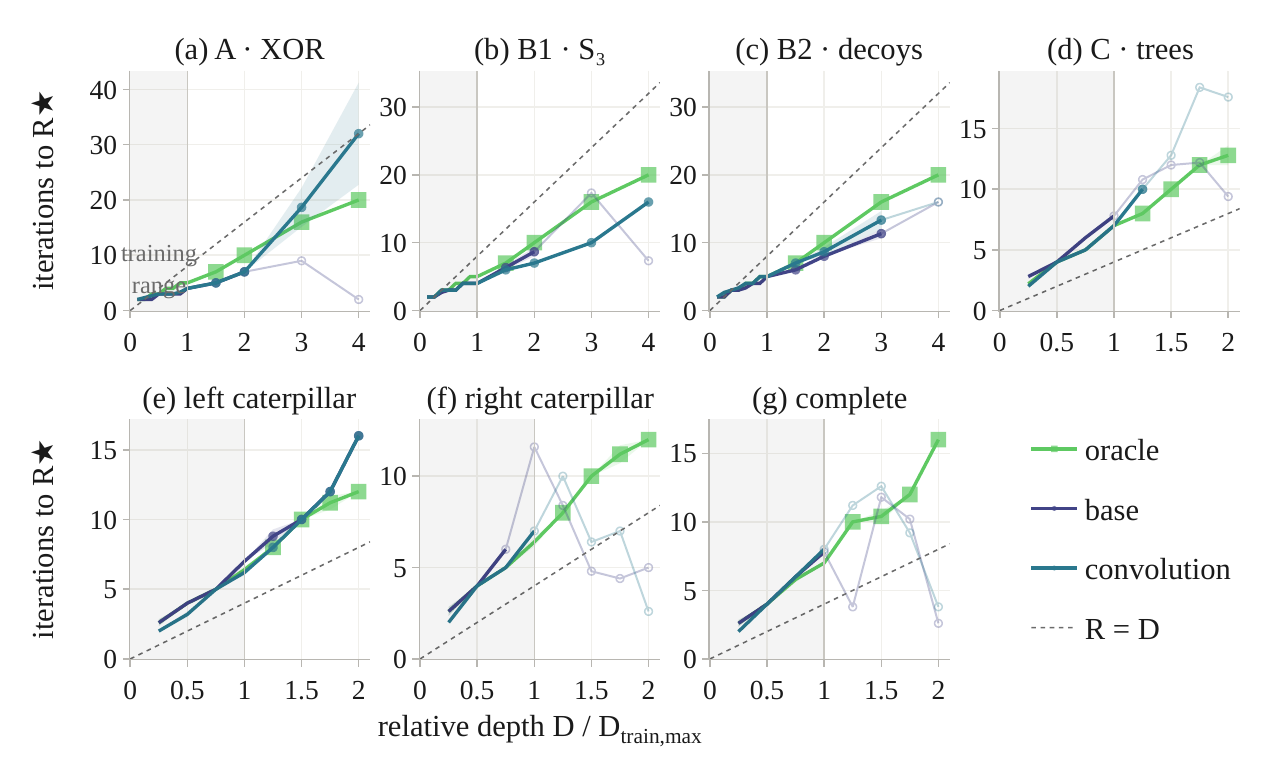}
  \caption{\textbf{Iterations to $R^\star$.} $R^\star$ against relative depth
  $D/D_{\mathrm{train,max}}$, on the grid of \Cref{fig:main}. Where the oracle
  extrapolates, $R^\star$ grows with depth. When the base model fails, it
  stops growing although budgets up to $128$ are available. $R^\star$ is
  relative to each model's own best accuracy. A low value for a failing
  model thus means its output stops changing early (not that it is accurate).}
  \label{app:fig:rstar}
  \end{figure}

  For each depth, $R^\star$ is the smallest budget of this sweep reaching
  $95\%$ of the model's best accuracy at that depth. \Cref{app:fig:rstar} gives $R^\star$ for
  every model and task. Where a model extrapolates, $R^\star$ grows with depth: the oracle
  needs $5$, $10$ and $20$ iterations at scan depths $8$, $16$ and $32$, and $8$ to $13$ on ragged
  trees from depth $5$ to $8$.
  Where it fails, however, $R^\star$ stops growing (base on B1: $8.7$ at depth $16$, $7.3$ at
  depth $32$), because its best accuracy falls and
  is reached within a few iterations.

  \subsection{Capacity}
  \label{app:capacity}
  The sweep varies the hidden width ($64$--$512$) and the number of layers
  in the repeated block ($2$, $4$, $8$), spanning $0.13$M--$34$M
  parameters. Training steps, batch size and optimizer settings are those of
  \Cref{app:tab:training}. Therefore compute grows with size. Every scan
  configuration reaches at least $0.99$ at training depth $8$. On A and B1,
  width is what helps: at width $512$ the base model reaches $0.98$ and
  $0.97$ at depth $32$. On B2, the best sizes reach $0.73$ (base) and
  $0.85$ (convolution), and gains are not monotonic in size. The tree sweep
  is sparse: hollow markers denote sizes below $0.95$ at training depth $4$,
  whose extrapolation scores are not informative. Convolution on A and B1
  already reaches $1.00$ and was not scaled.

  \paragraph{Training budget.} At the base size, each configuration is also trained $4\times$
  and $16\times$ longer, with its own cosine schedule. Data are generated online which also
  multiplies the number of examples seen (\Cref{app:tab:controls}, \Cref{app:fig:trainbudget}).

  \begin{figure}[h]
  \centering
  \includegraphics[width=0.88\textwidth]{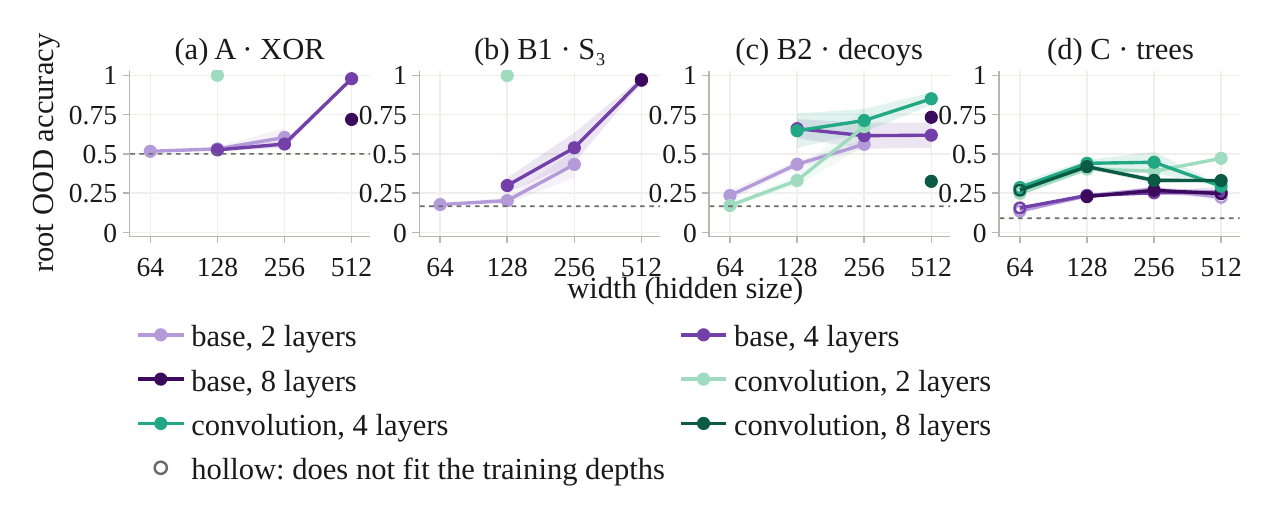}
  \caption{Root accuracy beyond the training range against hidden width,
  one line per number of layers in the repeated block (darker: more
  layers). Hollow markers: insufficient fit to the training range.}
  \label{app:fig:capacity}
  \end{figure}

  \subsection{Positional encodings}
  \label{app:other}
  Two controls replace RoPE and keep everything else fixed. No
  positional term (NoPE) removes position from attention entirely, without the
  convolution. FIRE \citep{liFunctionalInterpolationRelative2024} replaces RoPE with a causal per-head
  bias from a two-layer ReLU MLP of width $32$, whose input is
  \[
   \frac{\log(1+i-j)}{\max\{\log(1+i),\log(1+\ell)\}},
  \]
  where $\ell$ is a learned floor. Both fit the training range and neither
  extrapolates better than RoPE. On the scans, both end at chance at depth
  $32$. On trees, FIRE falls from $0.65$ at depth $5$ to $0.13$ at depth
  $8$, against $0.49$ and $0.15$ for RoPE.

  \begin{figure}[h]
  \centering
  \includegraphics[width=0.88\textwidth]{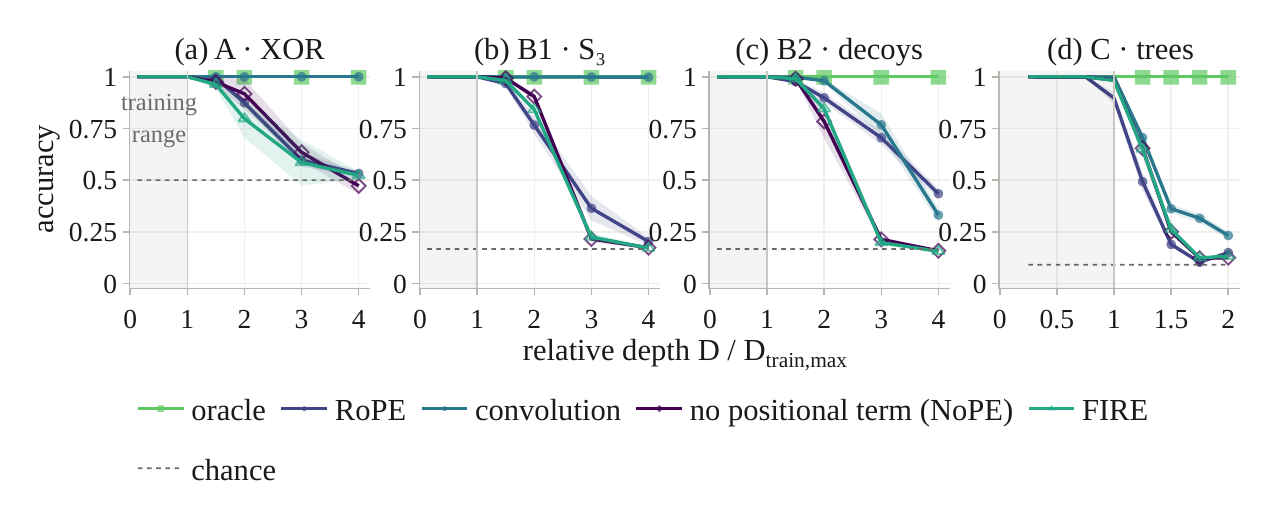}
  \caption{\Cref{fig:main} (top row) with the two positional controls
  added.}
  \label{app:fig:positional}
  \end{figure}

  \paragraph{Convolution width.} On B2, the operand lies two to four
      positions back, and a causal kernel of width $k$ reaches offsets up to $k-1$ in
      one iteration. Width $4$ covers offsets $2$ and $3$ but leaves depth-$32$ accuracy unchanged ($0.34$
      against $0.35$ for width $3$). Width $5$, the first to
      cover every offset, does not reliably help ($0.50$ at depth $32$) (\Cref{app:fig:conv4}).

  \subsection{Fixed-depth and chain-of-thought models}
  \label{app:cot}
\begin{figure}[h]
    \centering
    \includegraphics[width=0.88\textwidth]{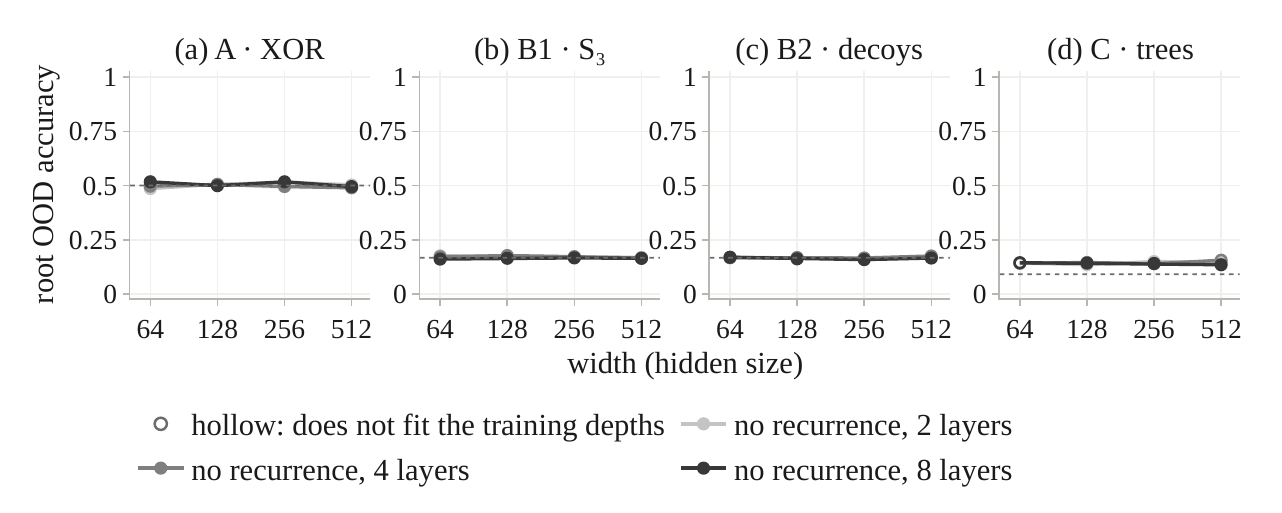}
    \caption{As \Cref{app:fig:capacity}, for the fixed-depth model (no recurrence).}
    \label{app:fig:norec}
    \end{figure}

  \paragraph{Fixed depth.} The layers of the repeated block are untied and
  applied once, keeping the embedding, RoPE attention, data, loss and
  parameter count. Across the same size grid (\Cref{app:fig:norec}), this model stays at chance
  beyond the training range on every task, and most tree sizes do not fit
  the training range.

  \paragraph{Chain of thought.} We compare with chain of thought on ragged trees, the hardest task on the ladder, to test whether
     generating intermediate results as tokens extrapolates better than computing them in the loop. A causal decoder with the same backbone is
  trained with teacher forcing on an explicit trace, and its final value is
  scored after greedy decoding. The trace records one reduction at a time (\Cref{app:tab:cotformats}). A scratchpad variant rewrites the whole reduced expression at each step. Values, operators and
  separators each occupy one token. Sequences are capped at $1{,}200$
  tokens, and decoding stops at EOS or the cap. CoT models use four
  layers and about $1.05$M parameters, twice the base model, with three
  seeds. The trace model reaches $0.97$ at depth $4$,
  $0.59$ at depth $5$ and $0.10$ at depth $8$ whereas the scratchpad falls to   $0.15$ already at depth $5$ (\Cref{app:fig:recurrence}). Larger trace models, up to $34$M parameters, fit depth $4$ and fall beyond it in the same way, as does a $4.2$M model trained $4\times$ and $16\times$ longer ($0.65$, $0.62$ and $0.59$ at depth $5$; \Cref{app:fig:cot}).

  \begin{table}[h]
  \caption{Tree CoT formats. The scratchpad rewrites the expression after
  reducing all ready subexpressions. The trace records one reduction at a
  time.}
  \vspace{1em}
  \centering\small
  \begin{tabular}{@{}lp{.72\linewidth}@{}}
  \toprule
  Format & Example (arithmetic modulo $11$)\\
  \midrule
  Prompt & \texttt{3 5 + 9 2 - *}\\
  Scratchpad & \texttt{> 8 7 * > 1 <eos>}\\
  Trace & \texttt{> 3 5 + = 8 > 9 2 - = 7 > 8 7 * = 1 <eos>}\\
  \bottomrule
  \end{tabular}
  \label{app:tab:cotformats}
  \end{table}

  \subsection{Open-weight recurrent model}
  \label{app:huginn}
\begin{figure}[h]
    \centering
    \begin{minipage}[t]{0.32\linewidth}
      \centering
      \includegraphics[width=\linewidth]{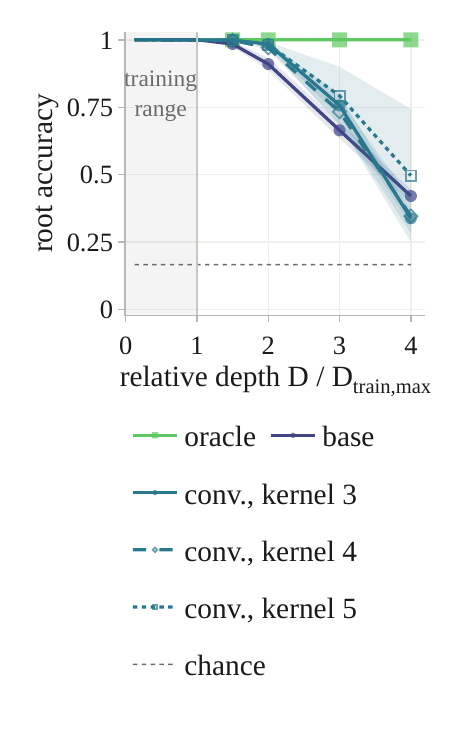}
      \caption{B2 with convolution kernel $3$, $4$ and $5$ (three seeds each).}
      \label{app:fig:conv4}
    \end{minipage}\hfill
    \begin{minipage}[t]{0.32\linewidth}
      \centering
      \includegraphics[width=\linewidth]{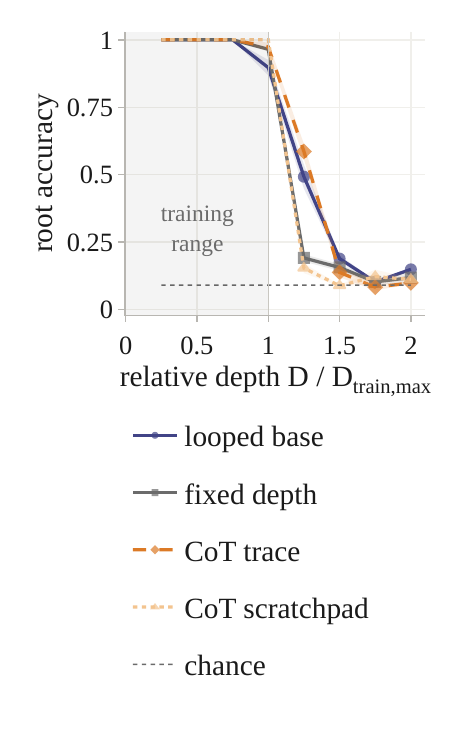}
      \caption{Ragged trees: looped base model, fixed-depth model (best
      fitting size) and chain-of-thought trace and scratchpad.}
      \label{app:fig:recurrence}
    \end{minipage}\hfill
    \begin{minipage}[t]{0.32\linewidth}
      \centering
      \includegraphics[width=\linewidth]{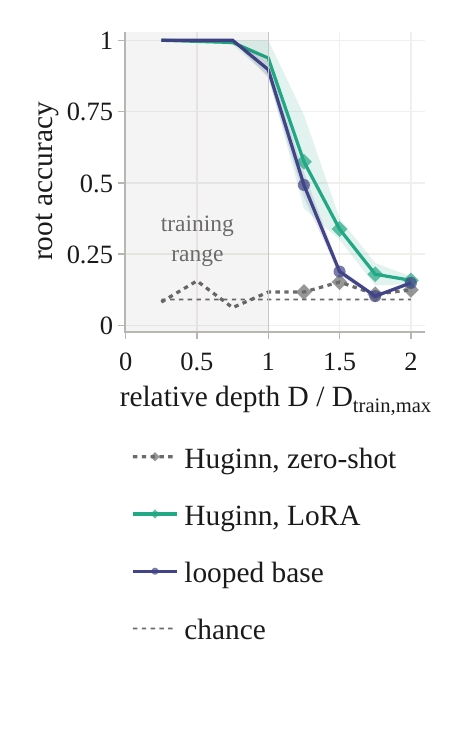}
      \caption{Huginn on ragged trees, zero-shot and after LoRA, with the
      looped base model.}
      \label{app:fig:huginn}
    \end{minipage}
  \end{figure}

  We adapt the $3.5$B-parameter \texttt{tomg-group-umd/huginn-0125}
  \citep{geipingScalingTestTimeCompute2025} with LoRA, using postfix strings
  and loss at operator tokens (\Cref{app:tab:huginn}). Predictions take
  the argmax over the eleven value symbols. At each depth, the recurrent
  budget is selected on half of that depth's evaluation set and scored on
  the other half. Each seed trained for about $48$ H100-hours across
    checkpointed $24$-hour jobs, and was stopped before the planned
    $20{,}000$ steps, so we evaluate the last checkpoints ($16{,}750$ and
    $17{,}500$ steps). By then the cosine schedule had reduced the learning
    rate below $7\%$ of its peak, and training loss had stayed below
    $10^{-4}$ for over $4{,}000$ steps. Zero-shot, the model stays at chance. After adaptation it
  reaches $0.94$ at depth $4$, but falls to $0.57$ at depth $5$ and $0.16$   at depth $8$ (\Cref{app:fig:huginn}).

  \begin{table}[h]
  \caption{Huginn adaptation. Gradient accumulation gives the effective
  batch size. Results average the two available seeds.}
  \vspace{1em}
  \centering\small                    
  \begin{tabular}{@{}lp{.58\linewidth}@{}}
  \toprule
  Setting & Value\\
  \midrule
  Data & Fixed $5{,}000$ ragged trees per depth $1$--$4$; $p=0.5$\\
  LoRA & Rank $32$, $\alpha=64$, dropout $0$; all linear layers
  in prelude, core, and coda\\
  AdamW & Learning rate $10^{-4}$, $\beta=(0.9,0.95)$,
  weight decay $0.01$\\
  Schedule / effective batch & $200$ warm-up steps, cosine decay / $256$\\
  Training recurrence & $24$ untracked $+$ $8$ tracked iterations\\
  Completed steps & $16{,}750$ and $17{,}500$ in two seeds
  (planned: $20{,}000$)\\
  Evaluation budgets & $\{4,8,16,32,64\}$\\
  \bottomrule
  \end{tabular}
  \label{app:tab:huginn}
  \end{table}

  \subsection{Test-time compute}
  \label{app:flops}
  \Cref{fig:flops} draws each model as a trajectory over tree depths $5$--$8$,
  at the inference FLOPs it spent and the accuracy it reached. We count
  $2\times(\text{parameters applied})\times(\text{tokens processed})$, so a block
  repeated $R$ times is charged $R$ times its parameters, and Huginn's recurrent
  core four layers per recurrence. Attention-matrix FLOPs are omitted. Looped
  models are read at the smallest budget reaching $95\%$ of their own best
  accuracy at that depth which can explain why their values differ slightly from the
  adaptive-halting curves of \Cref{fig:main}. CoT and fixed-depth models have no
  budget to choose. Huginn's token count uses our postfix length, a lower bound
  on its tokenized prompt.

  \section{Additional analyses}
  \label{app:additional}
  \raggedbottom

\begin{figure}[H]
  \centering
  \includegraphics[width=0.88\textwidth]{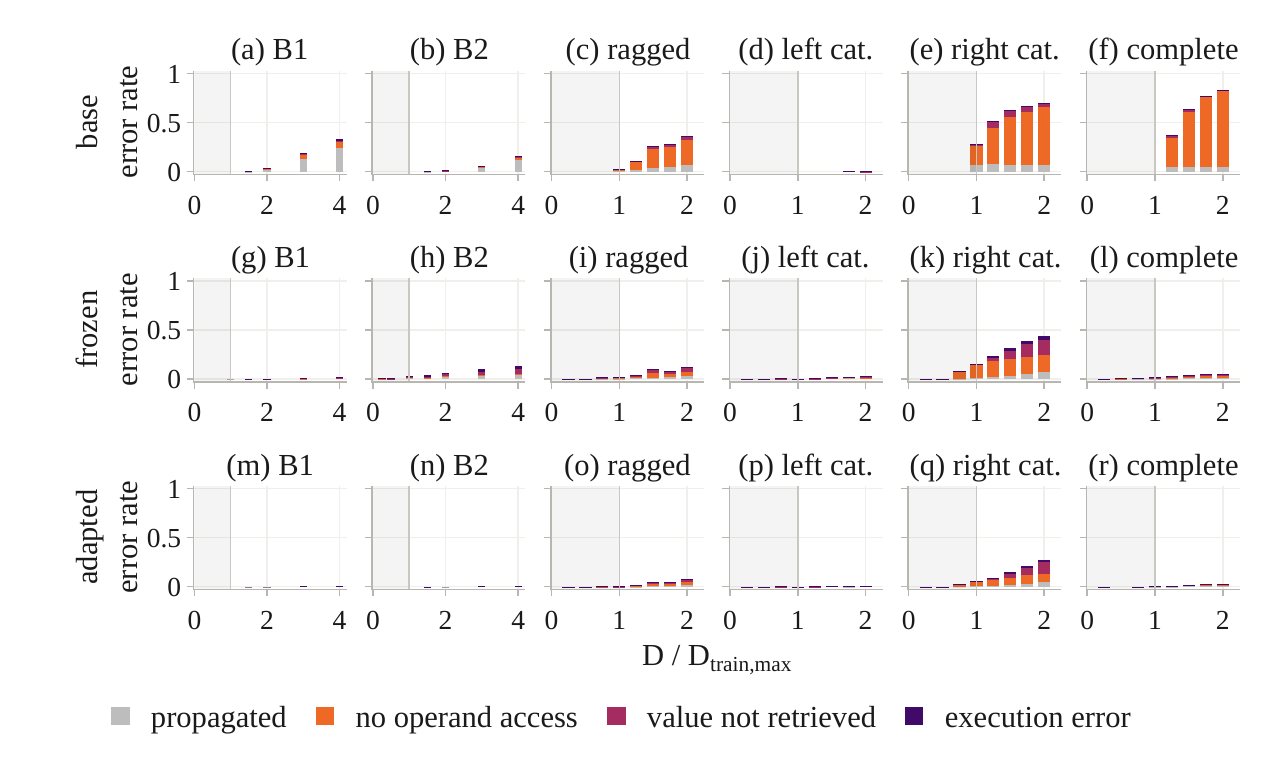}
  \caption{\textbf{Error decomposition, every task and condition.} Share of operators that are wrong,
  split by cause as in \Cref{fig:errors}, on B1, B2 and the four tree families. Rows: the base
  model, with the operand mask inserted (frozen), and after 50-steps adaptation. Mean over seeds.}
  \label{app:fig:errsplitall}
  \end{figure}

\begin{figure}[H]
  \centering
  \includegraphics[width=0.88\textwidth]{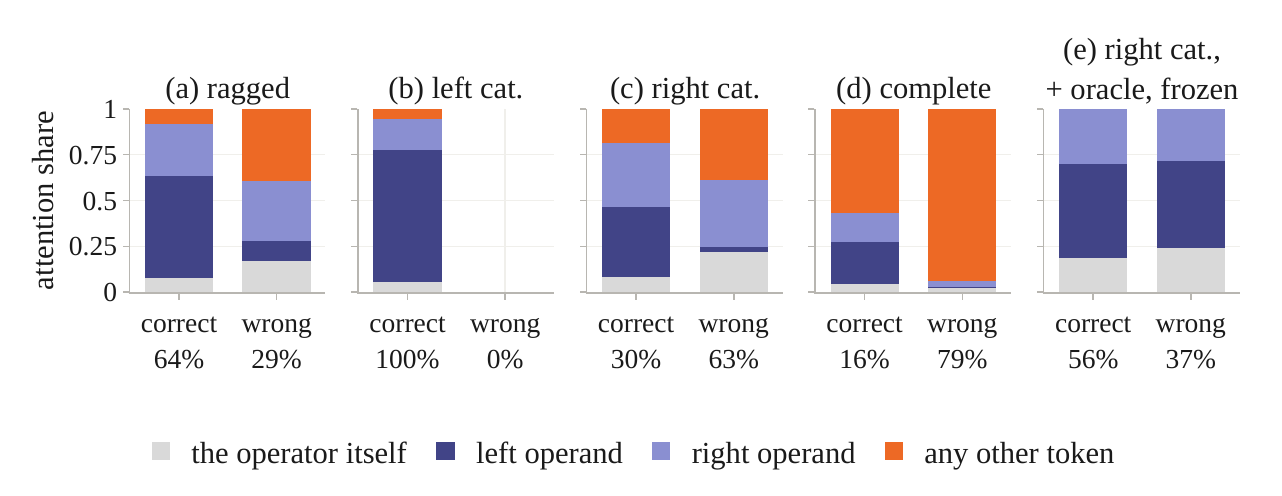}
  \caption{\textbf{Attention of the left-operand head at depth $8$.} Share on the operator itself,
  its left operand, its right operand and all other tokens, averaged over correct operators and
  over operators with a local error. Under each bar, the group's share of all operators.
  (a)--(d) base model; (e) right caterpillars with the operand mask inserted (frozen).}
  \label{app:fig:attention}
  \end{figure}

\begin{figure}[H]
  \centering
  \includegraphics[width=0.88\textwidth]{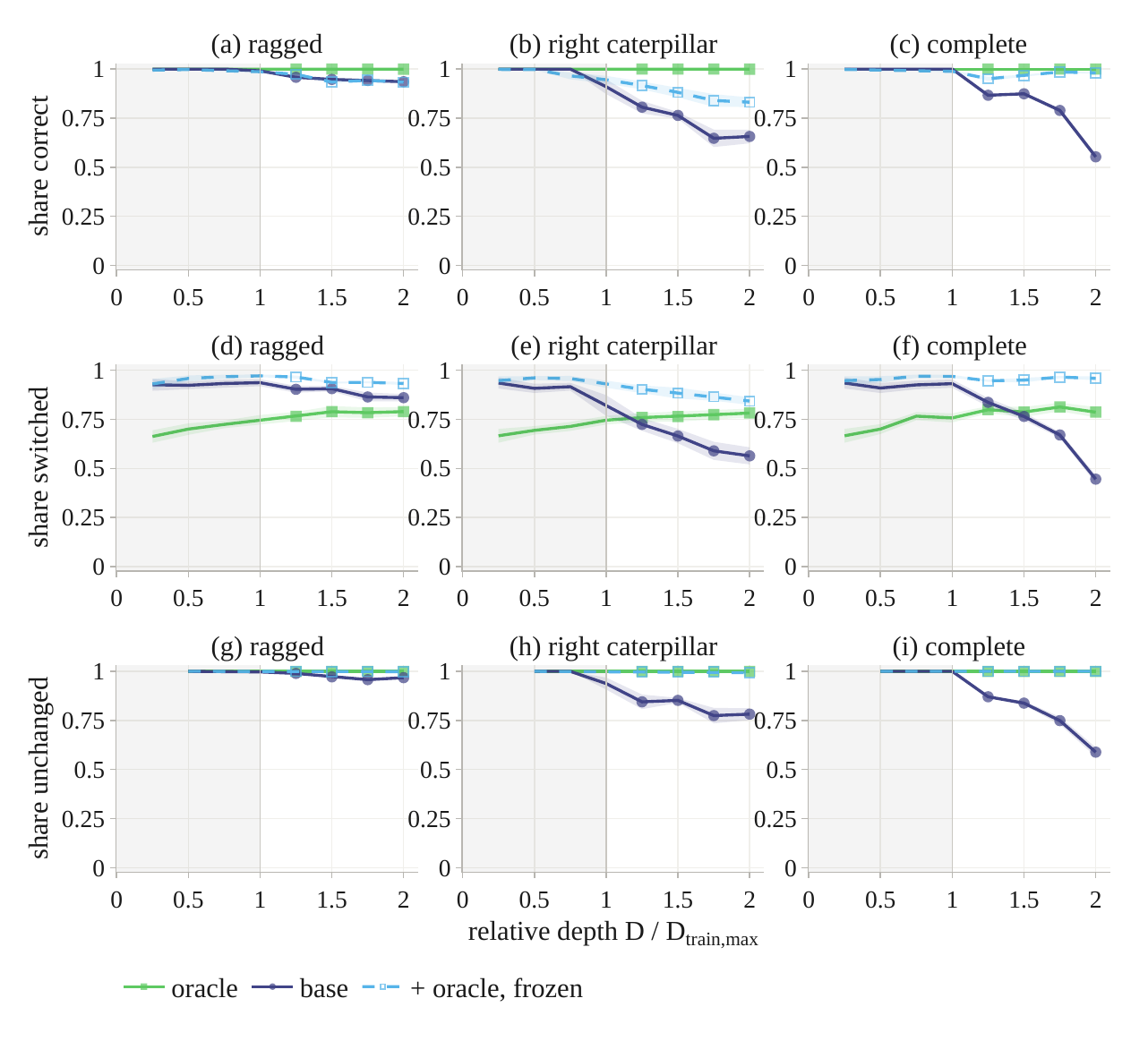}
  \caption{\textbf{Perturbation tests on trees.} Among operators correct before the change, the
  share whose output follows \Cref{eq:computation} after it. Top: leaves under the left operand
  resampled so the output should change as the operation predicts. Middle: the left operand's
  state taken from an input with other leaves under it so the output should switch to the
  operation applied to the new left value. Bottom: leaves outside the subtree resampled so the
  output should not change. \Cref{app:errsplit} explains the method for each row.}
  \label{app:fig:perturb}
  \end{figure}

\begin{figure}[H]
  \centering
  \includegraphics[width=0.88\textwidth]{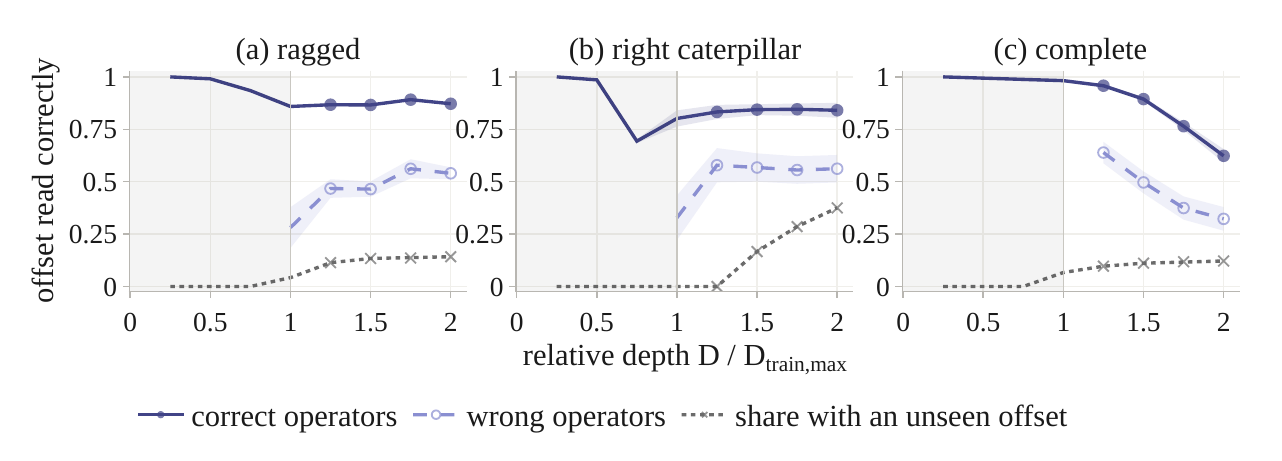}
  \caption{\textbf{Offset probe, base model.} Accuracy of a linear probe reading, from an
  operator's state, how many tokens back its left operand is, for correct and wrong operators
  (propagated errors included) whose offset occurs in the probe's fitting draws; dotted: share of
  operators whose offset does not (\Cref{app:errsplit}).}
  \label{app:fig:where}
  \end{figure}

\begin{figure}[H]
  \centering
  \includegraphics[width=0.88\textwidth]{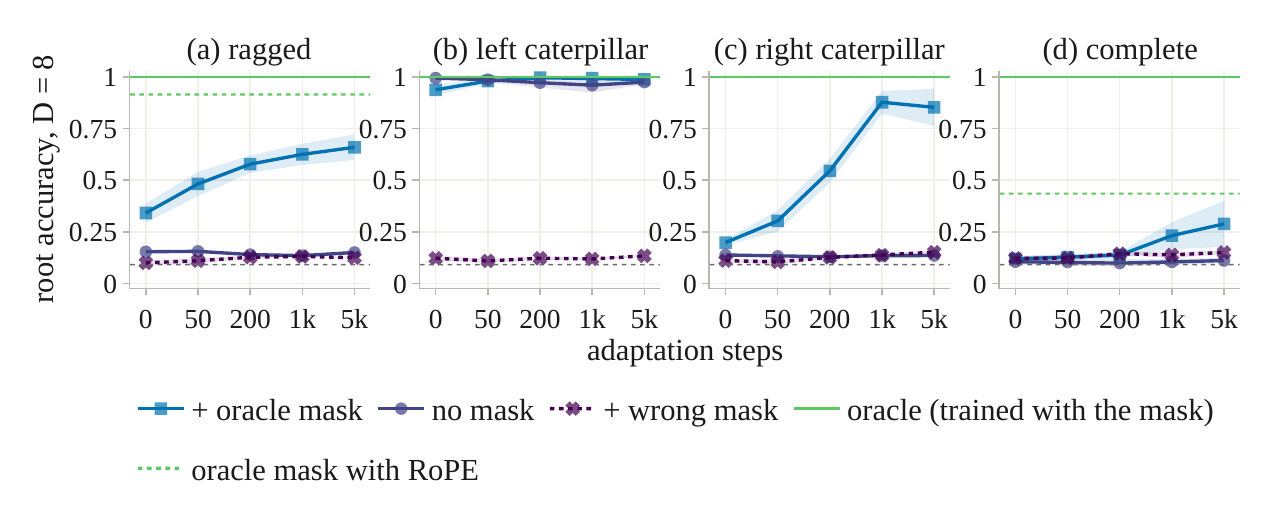}
  \caption{\textbf{Adaptation against steps, depth $8$.} Root accuracy of the base checkpoint
  on the four tree families after $0$ (frozen) to $5{,}000$ adaptation steps on ragged trees, with
  the true operand mask, no mask, or a wrong mask, against the oracle model and the oracle mask
  with RoPE (\Cref{app:fig:oraclerope}). Five seeds.}
  \label{app:fig:adaptsteps}
  \end{figure}

\begin{figure}[H]
  \centering
  \includegraphics[width=0.88\textwidth]{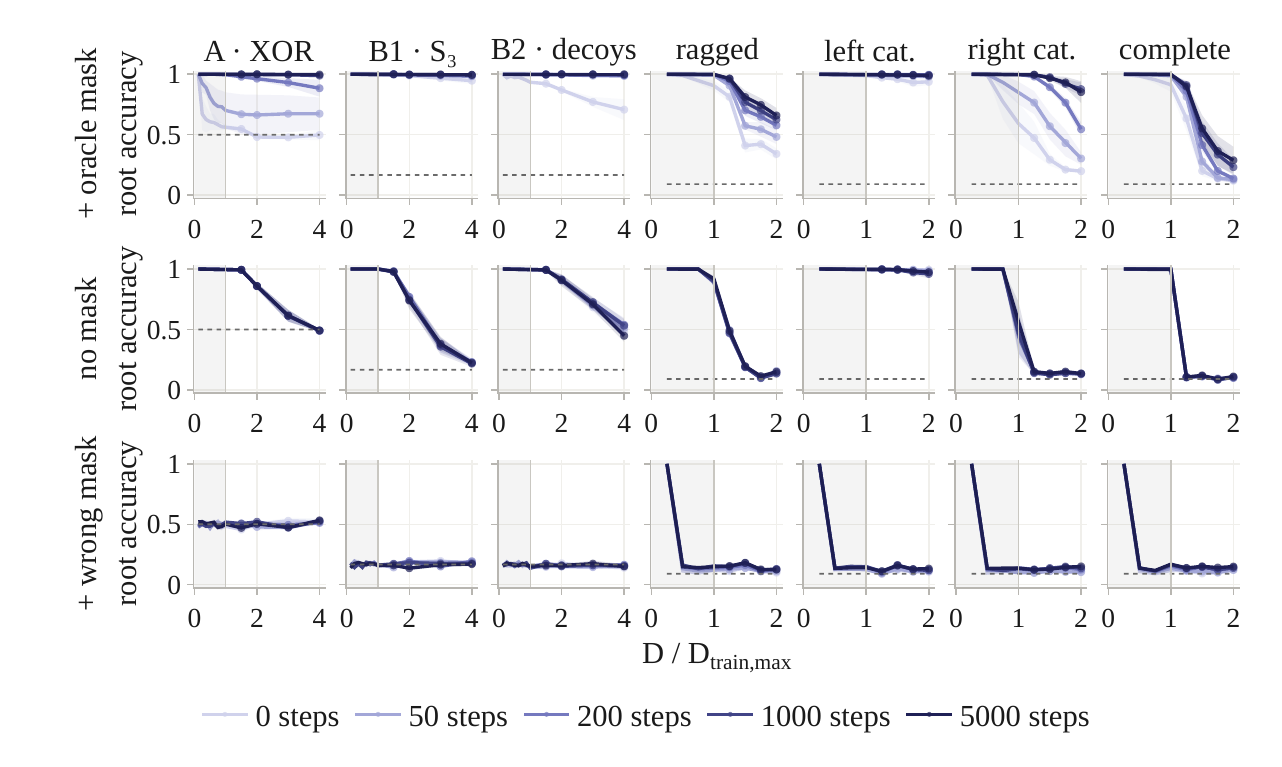}
  \caption{\textbf{Adaptation against steps, every task and depth.} Root accuracy of the base checkpoint after $0$
  (frozen), $50$, $200$, $1{,}000$ and $5{,}000$ adaptation steps (darker: more). Rows: the mask
  used during adaptation and at test. Tree models are adapted on ragged trees. Five seeds on
  trees, three on scans.}
  \label{app:fig:adaptgrid}
  \end{figure}

\begin{figure}[H]
  \centering
  \includegraphics[width=0.88\textwidth]{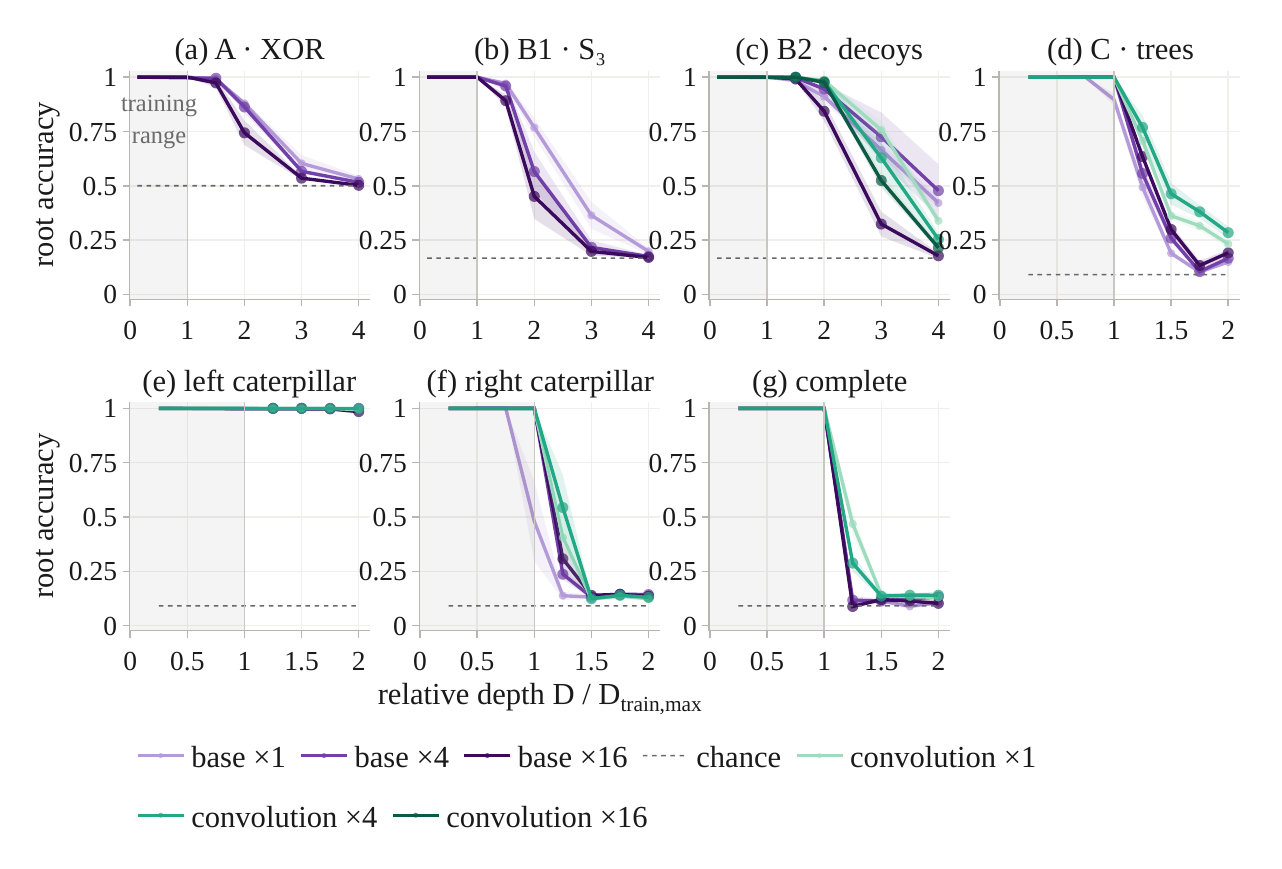}
  \caption{\textbf{Training budget.} \Cref{fig:main} for the base and convolutional models
  trained $1\times$, $4\times$ and $16\times$ as long. The convolution is not retrained on A and
  B1, nor $16\times$ on trees. $16\times$ trees: three seeds.}
  \label{app:fig:trainbudget}
  \end{figure}

\begin{figure}[H]
  \centering
  \includegraphics[width=0.88\textwidth]{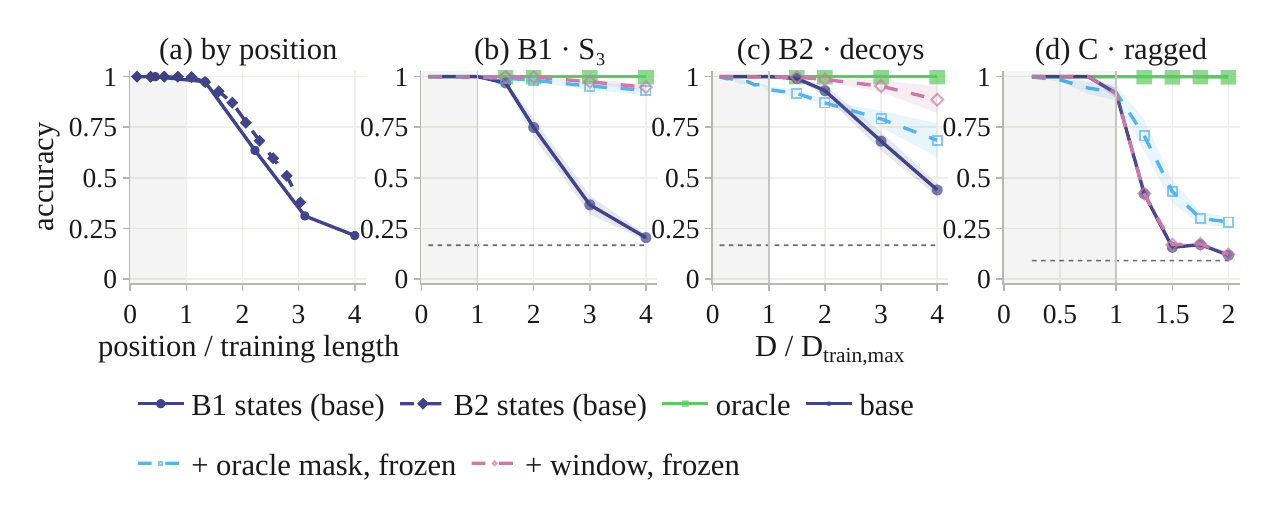}
  \caption{\textbf{Scans by position, and a recency window.} (a) Share of correct counted states
  of the base model at test depths $12$--$32$, by position relative to the longest training stream
  (B1: $9$ tokens; B2: about $33$). (b--d) Root accuracy of the frozen base model with the operand
  mask inserted, or with each token's attention restricted to the last $K$ tokens, $K$ the length
  of the longest training input.}
  \label{app:fig:scans}
  \end{figure}

\begin{figure}[H]
    \centering
    \includegraphics[width=0.58\textwidth]{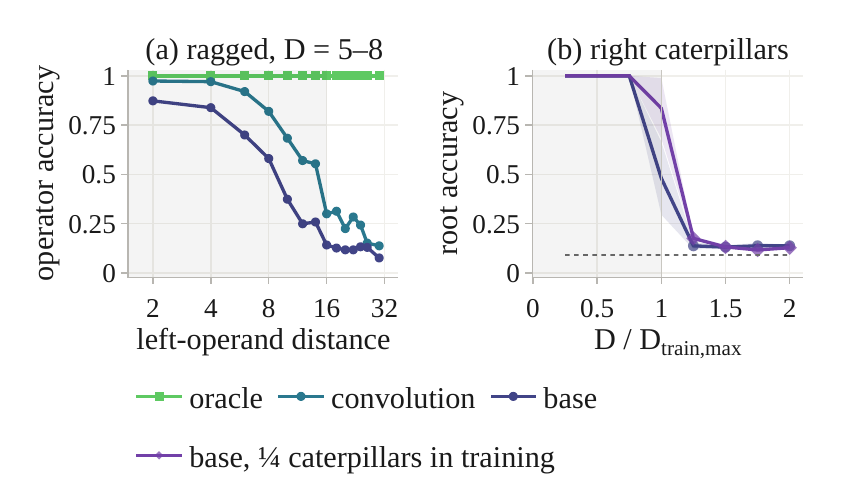}
    \caption{\textbf{Trees by operand distance, and caterpillar "augmented" training.} (a) Operator accuracy by operand distance: share of correct operators (propagated
    errors included) on ragged trees at depths $5$--$8$, by left-operand distance in tokens;
    shaded: distances seen in training. (b) Why the base model fails on right caterpillars at
    depth $4$: the base model, and the same model trained with a quarter of its batches drawn as
    caterpillars. Five seeds.}
    \label{app:fig:trees}
  \end{figure}

\begin{figure}[H]
    \begin{minipage}[t]{0.48\textwidth}
      \centering
      \includegraphics[width=0.94\linewidth]{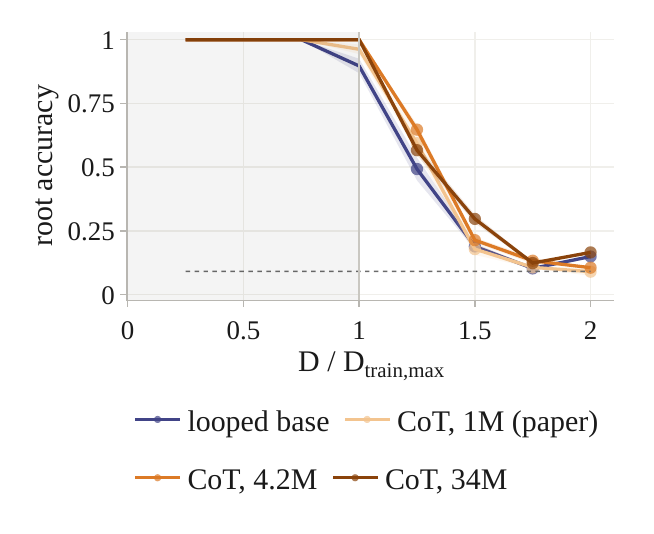}
      \caption{\textbf{Larger chain-of-thought models.} Root accuracy of the trace model at
      $1$M (\Cref{app:cot}), $4.2$M and $34$M parameters, and the looped base model. Ragged trees,
      three seeds.}
      \label{app:fig:cot}
    \end{minipage}\hfill
    \begin{minipage}[t]{0.48\textwidth}
      \centering
      \includegraphics[width=0.94\linewidth]{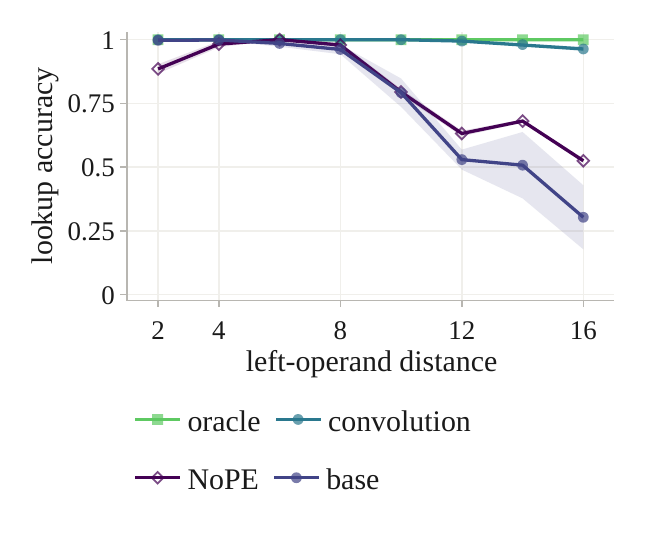}
      \caption{\textbf{Seen operand distances.} Lookup accuracy of operators $i$ at stack
      height $h(i)=1$ (\Cref{eq:treebinding}), by distance $i-b_1(i)$ to their left operand.
      Training trees contain every distance shown. Each lookup's accuracy is fitted from root
      accuracy, assuming a tree is correct only when all its lookups are (or by chance); mean
      $\pm 1$ s.e., five seeds. The convolutional model differs from the base model in two ways:
      it removes RoPE and adds a convolution. NoPE removes RoPE only, separating the two. The
      convolution keeps long distances, while the base model and NoPE lose them.}
      \label{app:fig:lookups}
    \end{minipage}
  \end{figure}

  This appendix collects the error decomposition of \Cref{sec:errors} and its checks
  (\Cref{app:fig:errsplitall,app:fig:attention,app:fig:perturb,app:fig:where}; method in
  \Cref{app:errsplit}), the adaptation sweep of \Cref{sec:interventionresults}
  (\Cref{app:fig:adaptsteps,app:fig:adaptgrid}) and the controls of \Cref{sec:failure}
  (\Cref{app:fig:trainbudget,app:fig:scans,app:fig:trees,app:fig:cot,app:fig:lookups}).

\end{document}